\documentclass[11pt,a4paper]{article}

\usepackage[margin=0.90in]{geometry}
\usepackage{amsmath,amssymb,amsthm}
\usepackage{booktabs}
\usepackage{graphicx}
\usepackage{hyperref}
\hypersetup{hidelinks}
\usepackage{natbib}
\usepackage{xcolor}
\usepackage{microtype}
\usepackage{enumitem}
\usepackage{placeins}
\newtheorem{proposition}{Proposition}

\title{\textbf{Efficient Adaptation of EEG Foundation Models:\\
Exact Subspace Bayes and Calibrated Fusion}}

\author{
  Sergey Musienko\\
  Nimbus BCI Inc.\\
  \texttt{sergey@nimbusbci.com}
}
\date{December 22, 2026}

\begin{document}
\maketitle

\begin{abstract}
Pretrained electroencephalography (EEG) foundation models (FMs) emit high-dimensional, multi-token features ($d \in [192, 107{,}008]$), yet cross-session few-shot adaptation exposes three failures: unfloored covariance priors collapse on ill-conditioned spectra, global token averaging erases electrode topography, and fixed-penalty linear probes miscalibrate badly under session shift while dense covariance heads require $1\text{--}87\text{ GB}$ of RAM. We address these issues for frozen embeddings and small calibration budgets without backpropagation.

First, strictly under isotropic zero-mean Normal-Inverse-Wishart (NIW) priors, we prove that full $d$-dimensional Bayesian LDA---including $\kappa_0$ tuning, Student-$t$ scoring, incremental updates, and Bartlett precision sampling---reduces losslessly via reduced QR decomposition to $O(rd)$ memory ($r \le n$). Parity holds to $\le 1.08 \times 10^{-12}$ up to $d=2{,}048$, and $d=107{,}008$ fits in $181.6\text{ ms}$ and $49.04\text{ MB}$ instead of $87.36\text{ GB}$. The capped-rank streaming variant ($r_{\max}=64$) is a bounded-memory approximation cutting basis memory $6.7\times$ ($37.12 \to 5.50\text{ MB}$) while lowering ECE.

Second, temporal-only averaging (\texttt{patch\_mean}) lifts 40-shot MI decoding on $34/34$ subjects ($+6.90\text{--}7.49\text{ pp}$), beats flattened \texttt{QR-LDA\_cv} and PCA, and outperforms untuned 10-epoch \texttt{BaLoRA} as well as tuned standard LoRA/full fine-tuning with linear heads on \textsc{BNCI2014-001} ($n=9$). Replacing LoRA's linear head with \texttt{QR-LDA\_cv} recovers $+7.6\text{--}9.8\text{ pp}$. Across $34$ MI subjects, \texttt{NimbusLDA} beats CV+temperature-scaled logistic regression on \textsc{NeuroRVQ} by $+1.90\text{ pp}$ ($p=0.00030$, $8.8\times$ faster fit) and matches its calibration on \textsc{CBraMod}.

Third, across $53$ subjects and $6$ FM backbones (\textsc{UBM}, \textsc{REVE}, \textsc{BIOT}, \textsc{LaBraM}, \textsc{NeuroRVQ}, \textsc{CBraMod}; $8$ checkpoints), classical $8\text{--}30\text{ Hz}$ \textsc{TS}/\textsc{CSP} still lead narrowband MI, while FMs win overnight Sleep-EDF. Posterior-level fusion beats both paradigms: triple scaled Product-of-Experts (\textsc{TS}+\textsc{NeuroRVQ}+\textsc{CBraMod}) improves over \textsc{TS} on $4/4$ corpora ($0.7462 \to 0.7727$, $+2.65\text{ pp}$, $p=0.00095$). We pair this with risk-controlled abstention (\textsc{RCPS-UCB}, not safety certification), robust \texttt{OODGuard} perturbation detection, and physical bad-channel removal ($+4.71\text{--}6.25\text{ pp}$ on \textsc{NeuroRVQ}).
\end{abstract}

\section{Introduction}

\begin{figure}[t]
\centering
\includegraphics[width=0.99\textwidth]{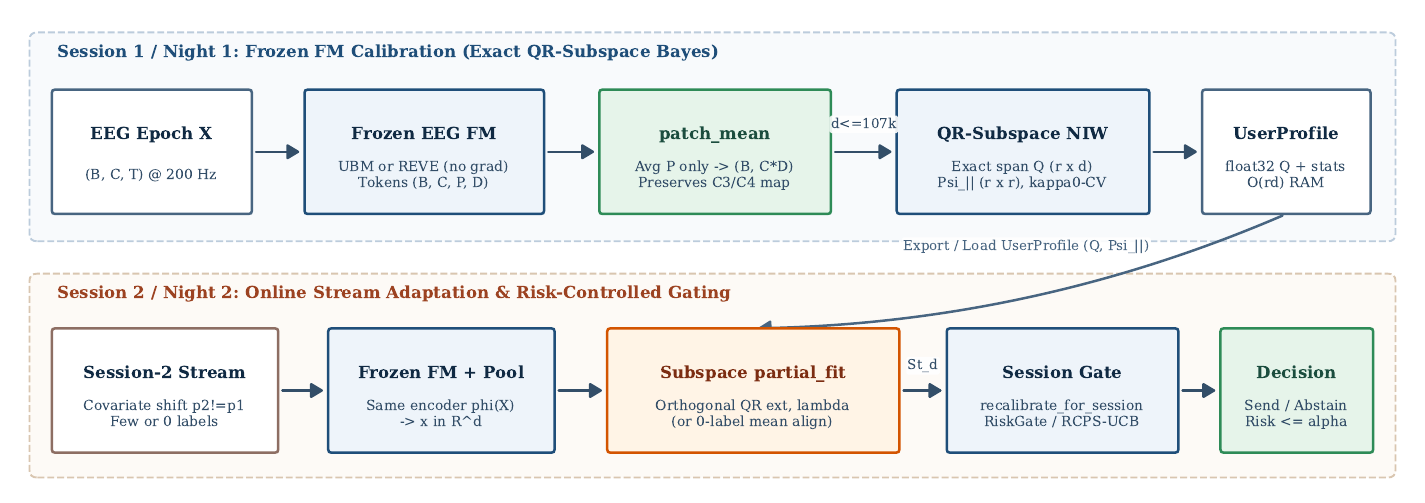}
\caption{Closed-loop cross-session adaptation pipeline. Session~1 extracts electrode-preserving \texttt{patch\_mean} embeddings from a frozen FM, fits an exact reduced-QR NIW posterior in $O(rd)$ memory, and serializes a compact \texttt{float32} subspace state. Session~2 applies incremental \texttt{partial\_fit} (or zero-label alignment) and recalibrates distribution-free selective gates (\texttt{RiskGate} / \textsc{RCPS-UCB} and conformal sets) at target risk $\alpha = 0.10$.}
\label{fig:pipeline}
\end{figure}

Self-supervised EEG foundation models (FMs) such as Meta FAIR's Universal Brain (\textsc{UBM-Tiny} at $d=192$, \textsc{UBM-Base} at $d=768$; \citealp{meta2025ubm}) and spatio-temporal token transformers such as \textsc{REVE} (\textsc{REVE-Base} at $d_{\text{tok}}=512$, \textsc{REVE-Large} at $d_{\text{tok}}=1216$; \citealp{elouardi2025reve}) aim to provide cross-montage, cross-subject EEG representations for brain--computer interfaces (BCIs) and clinical sleep staging. In low-resource deployments, however, an edge or clinical system rarely fine-tunes hundreds of millions of backbone parameters per user: it freezes the FM, collects $n \in \{20, 40, 80\}$ or a short calibration block in Session~1, stores a compact user state, and must operate reliably on Session~2 or Night~2 despite impedance drift, non-stationary rhythms, and feature dimensions far exceeding few-shot calibration counts ($d \gg n$; Figure~\ref{fig:pipeline}).

Evaluated under realistic cross-session protocols, standard adaptation recipes fail in three distinct ways:
\begin{enumerate}[leftmargin=1.5em]
  \item \textbf{High-dimensional covariance and prior collapse.} Plugging BCI linear discriminant heads with empirical Oracle Approximating Shrinkage (OAS; \citealp{ledoit2004wellconditioned}) or sample scatter into FM embeddings with spiked spectra and near-zero tail eigenvalues yields extreme condition numbers without an $I_d$ floor (on Sleep-EDF \textsc{UBM-Base}, $\kappa = 0.1913$, $\mathrm{ECE} = 0.3152$ vs.\ $\kappa = 0.7135$, $\mathrm{ECE} = 0.0797$ under our cross-validated isotropic prior). Conversely, fixed-penalty logistic probes miscalibrate severely across sessions ($\mathrm{ECE} = 0.2776$ vs.\ $0.0652$, $p = 5.82 \times 10^{-10}$ across $n=34$ 5-seed subject means), cured only by inner cross-validation plus Temperature Scaling, while unsupervised test-time prototype adaptation (\textsc{T3A}; \citealp{iwasawa2021t3a}) degrades below frozen calibration under EEG covariate shift ($\mathrm{BAcc}=0.4378$, $p = 5.20 \times 10^{-8}$).
  \item \textbf{Somatotopic erasure vs.\ dimensionality explosion.} Multi-token transformers emit a 4D grid $(B, C, P, D)$ over electrodes $C$ and temporal patches $P$. Global averaging across $(C, P)$ collapses motor-cortex lateralization ($\mathrm{C3}$ vs.\ $\mathrm{C4}$), losing $6.9\text{--}7.5\text{ pp}$ in 40-shot MI decoding (5 seeds), whereas flattening $(C\cdot P\cdot D)$ yields $d \in [14{,}336, 107{,}008]$ dimensions---requiring $1.6\text{--}87.4\text{ GB}$ just to store a $d \times d$ scatter matrix---and still underperforms temporal averaging by $2.1\text{--}2.5\text{ pp}$ due to temporal patch variance.
  \item \textbf{Unaccounted risk under session shift and finite gate sets.} Probability thresholds calibrated on Session~1 break on Session~2 (over-rejecting at $29\text{--}39\%$ acceptance or admitting excess errors). Moreover, calibrating marginal risk control on small Session-2 slices ($n_{\text{gate}} \in [40, 124]$) leaves $35.3\text{--}44.1\%$ of individual MI subjects above target risk $\alpha = 0.10$ after supervised \texttt{partial\_fit} ($29.4\text{--}52.9\%$ across all Day-2 \texttt{RiskGate} controls) unless finite-sample upper confidence bounds are used, and requires separating joint wrong-command share from conditional error among sent commands.
\end{enumerate}

\paragraph{Contributions.} We resolve these failure modes inside a pure-NumPy Bayesian adaptation framework (available in the open-source \texttt{nimbus-bci} library):
\begin{itemize}[leftmargin=1.5em,itemsep=1pt,topsep=2pt]
  \item \textbf{Exact Orthonormal-Subspace Conjugate Bayes \& Bartlett Sampling (Section~\ref{sec:subspace}).} Under isotropic zero-mean NIW priors ($\mu_0=0, \Psi_0=\psi_{\text{scale}} I_d$), full $d$-dimensional Bayesian LDA, $\kappa_0$ CV, incremental updates, and Bartlett precision sampling reduce losslessly to the $r \le n$ QR row-span plus orthogonal residual norms, matching dense predictions to $\le 1.08 \times 10^{-12}$ and cutting memory from $87.36\text{ GB}$ to $49.04\text{ MB}$ at $d=107{,}008$. Joint $(\kappa_0, \psi_{\text{scale}})$ CV also extends to subspace mode via $X / \sqrt{\psi_{\text{scale}}}$ without dense allocation.
  \item \textbf{Electrode-Preserving \texttt{patch\_mean} \& Head Choice (Sections~\ref{sec:pooling}, \ref{sec:balora}).} Averaging only over temporal patches (\texttt{patch\_mean}) outperforms global \texttt{mean} on $34/34$ MI subjects, beats flattened \texttt{QR-LDA\_cv} and PCA, and outperforms untuned \texttt{BaLoRA} plus tuned LoRA/full fine-tuning with linear heads on \textsc{BNCI2014-001} (Table~\ref{tab:tuned_lora_ft}). Replacing LoRA's linear head with \texttt{QR-LDA\_cv} closes most of the gap.
  \item \textbf{Evaluation Across $53$ Subjects \& $6$ FM Backbones (Section~\ref{sec:experiments}).} We evaluate $6$ FM backbones (\textsc{UBM}, \textsc{REVE}, \textsc{BIOT}, \textsc{LaBraM}, \textsc{NeuroRVQ}, \textsc{CBraMod}; $8$ pretrained checkpoints counting \textsc{Tiny}/\textsc{Base}/\textsc{Large} variants) across $19$ paired Sleep-EDF nights and $34$ MI subjects ($4$ corpora) against $8\text{--}30\text{ Hz}$ \textsc{CSP}/\textsc{TS}, tuned+temperature-scaled linear probes, BALD rejection, and \texttt{RiskGate} / \textsc{RCPS-UCB} abstention.
  \item \textbf{Late Log-Prob Fusion, Robustness, \& Bounded-Rank Compaction (Section~\ref{sec:fusion_compaction}).} Posterior-level fusion pairs classical \textsc{TS} with frozen FMs to beat both paradigms across $34$ MI subjects (pairwise \textsc{TS}+\textsc{REVE-Base} and triple \textsc{TS}+\textsc{NeuroRVQ}+\textsc{CBraMod} on $4/4$ corpora). We complement this with \texttt{median/MAD} \texttt{OODGuard} perturbation detection, physical bad-channel removal, and Fisher-first rank capping for streaming ($6.7\times$ smaller basis memory at $d=11{,}264$).
\end{itemize}

\section{Related Work}

\paragraph{Classical Spatial Filtering and Alignment in BCI.}
In band-limited motor imagery, Common Spatial Patterns (\textsc{CSP}; \citealp{blankertz2008csp}) and Riemannian geometry on symmetric positive-definite covariance matrices (\textsc{MDRM} and Tangent Space projections \textsc{TS-LDA}/\textsc{TS-LR}; \citealp{barachant2012riemannian}) remain strong, sample-efficient baselines when channel montages are fixed. Unsupervised covariance-space domain adaptation includes Euclidean Alignment (\textsc{EA}; \citealp{he2019ea}) and \textsc{CORAL} (\citealp{sun2016coral}). Because our \texttt{QR-LDA\_cv} head operates identically on $253$-dimensional Tangent Space features and $107{,}008$-dimensional FM tokens, we evaluate classical and foundation pipelines on equal calibration footing.

\paragraph{EEG Foundation Models and Low-Resource Adaptation.}
Large-scale EEG pretraining spans patch-tokenized transformers (\textsc{BIOT}; \citealp{yang2023biot}), discrete neural tokenizers (\textsc{LaBraM}; \citealp{jiang2024labram}), 4D spatio-temporal masked autoencoders (\textsc{REVE}; \citealp{elouardi2025reve}), and multi-modal neural transformers (\textsc{UBM}; \citealp{meta2025ubm}). Most prior benchmarks evaluate full fine-tuning, regularized linear probes, or low-rank adapters (\textsc{LoRA}; \citealp{hu2022lora}). We examine the few-shot frozen setting ($n \in [20, 200]$) across sessions, establishing both where frozen FMs trail specialized spatial covariance priors and how token pooling + closed-form conjugate priors compare against temperature-scaled linear probing and Bayesian LoRA.

\paragraph{Test-Time Adaptation, Selective Classification, and Risk Control.}
Centroid-based test-time adaptation (\textsc{T3A}; \citealp{iwasawa2021t3a}) updates class prototypes using unlabeled prediction entropy, which can collapse under EEG covariate shift without a calibrated prior. Distribution-free gating bounds false commands either via marginal conformal risk control (\texttt{RiskGate}) and conditional selective risk (\citealp{geifman2017selective}), finite-sample Clopper--Pearson upper confidence bounds (\textsc{RCPS}; \citealp{bates2021rcps}), or split-conformal prediction sets (\citealp{angelopoulos2023conformal}).

\paragraph{Relation to Companion Studies.}
This paper complements three earlier preprints from the same research program: \citet{musienko2026validation} validates parity of the underlying classical and deep decoding engine against independent \texttt{MNE}/\texttt{pyriemann}/\texttt{braindecode} references; \citet{musienko2026personalizer} introduces the trunk-agnostic Personalizer API evaluated mainly on convolutional encoders (\textsc{EEGNet}, \textsc{Shallow}, \textsc{Deep}, \textsc{Conformer}, \textsc{ATCNet}); and \citet{musienko2026ladder} studies \emph{when} to spend adaptation resources via a utility-priced control ladder. Here we focus specifically on \emph{high-dimensional frozen EEG foundation models} ($d \in [192, 107{,}008]$): lossless QR-subspace conjugate Bayes and Bartlett sampling, electrode-preserving token pooling, fair calibrated baselines, posterior-level \textsc{TS}+FM fusion, bounded-rank streaming compaction, and finite-sample \textsc{RCPS-UCB} risk control across $53$ human subjects and six FM backbones ($8$ checkpoints).

\section{Background and Problem Setup}

Let $\phi : \mathbb{R}^{C \times T} \to \mathbb{R}^d$ be a frozen EEG encoder mapping an epoch (resampled to $200\text{ Hz}$) to $x = \phi(E) \in \mathbb{R}^d$, after per-feature standardization fitted on Session-1 training trials. In Session~1 (or Night~1), the system observes labelled calibration trials $\mathcal{D}_1 = \{(x_i, y_i)\}_{i=1}^{n_1}$ ($y_i \in \{1,\dots,K\}$) and optional held-out validation $\mathcal{D}_1^{\text{val}}$. In Session~2 (or Night~2), covariate and label drift yield $p_2(x, y) \neq p_1(x, y)$, and the stream is partitioned into adaptation trials $\mathcal{D}_2^{\text{upd}}$, held-out gate recalibration $\mathcal{D}_2^{\text{gate}}$, and held-out evaluation $\mathcal{D}_2^{\text{eval}}$.

Under conjugate Bayesian LDA (shared covariance $\Sigma$; \citealp{murphy2012mlapp}), the Normal-Inverse-Wishart (NIW) prior is:
\begin{equation}
  \Sigma \sim \mathcal{IW}(\nu_0, \Psi_0), \qquad
  \mu_k \mid \Sigma \sim \mathcal{N}\!\left(\mu_{0}, \frac{1}{\kappa_0} \Sigma\right), \quad k=1,\dots,K,
\end{equation}
yielding closed-form posterior parameters $(\mu_k, \kappa_k, \nu, \Psi)$ after $n_1$ trials and a multivariate Student-$t$ posterior predictive distribution:
\begin{equation}
  p(y=k \mid x, \mathcal{D}) \propto \pi_k \, \text{St}_d\!\left(x \;\middle|\; \mu_k,\, \frac{\kappa_k + 1}{\kappa_k (\nu - d + 1)} \Psi,\, \nu - d + 1\right),
  \label{eq:studentt}
\end{equation}
with $\nu = \nu_0 + \sum_k n_k$, degrees of freedom $\text{df} = \nu - d + 1$, Student-$t$ log-normalizing constant $c(\text{df}, d) = \log\Gamma\!\big(\frac{\text{df}+d}{2}\big) - \log\Gamma\!\big(\frac{\text{df}}{2}\big) - \frac{d}{2}\log(\text{df}\,\pi)$, and log-pdf kernel
\begin{equation}
  \begin{aligned}
    \ell_k(x) &= \log \pi_k + c(\text{df}, d) - \frac{1}{2}\!\left[\log\det\Psi + d\log\frac{\kappa_k + 1}{\kappa_k \text{df}}\right] \\
    &\quad - \frac{\text{df} + d}{2}\log\!\left(1 + \frac{\kappa_k}{\kappa_k + 1}(x - \mu_k)^\top \Psi^{-1} (x - \mu_k)\right).
  \end{aligned}
  \label{eq:studentt_log}
\end{equation}
Naive evaluation of Eq.~\eqref{eq:studentt_log} requires storing $\Psi \in \mathbb{R}^{d \times d}$ ($8d^2$ bytes) and computing its Cholesky factor in $O(d^3)$ time. As comparison baselines, we also evaluate: (i) \texttt{Default LDA}, which sets $\kappa_0 = 0.05\,n_1$ and a data-scaled OAS-shrunk within-class covariance prior scatter $\Psi_0 = \hat{\Sigma}_{\text{OAS}}$, and (ii) \texttt{Probit}, a static one-vs-rest linear probit model $p(y=+1\mid x)=\Phi(w^\top x + c)$ with isotropic prior $w \sim \mathcal{N}(0, \tau^2 I_d)$ approximated via Expectation Propagation in the $n_1 \times n_1$ dual over trials.

\section{Exact Orthonormal-Subspace Conjugate Bayes}
\label{sec:subspace}

Under the high-dimensional isotropic prior $\mu_0 = 0$, $\Psi_0 = I_d$, and $\nu_0 = d + 2$ (yielding prior expectation $\mathbb{E}[\Sigma] = \Psi_0 / (\nu_0 - d - 1) = I_d$ and $\text{df} = n + 3 > 0$), let $X \in \mathbb{R}^{n \times d}$ contain calibration features ($n < d$), and let $X^\top = Q^\top R^\top$ be its reduced QR factorization so $Q \in \mathbb{R}^{r \times d}$ ($r = \min(n, d) \le n$) has orthonormal rows ($QQ^\top = I_r$) and $Z = X Q^\top = R^\top \in \mathbb{R}^{n \times r}$.

\begin{proposition}[Lossless Subspace Predictive Reduction]
\label{prop:subspace}
Let $\mu_0 = 0$, $\Psi_0 = I_d$, and extend $Q$ with any orthonormal complement $Q_\perp \in \mathbb{R}^{(d - r) \times d}$ spanning $\operatorname{row}(X)^\perp$. Then for any calibration matrix $X \in \mathbb{R}^{n \times d}$ and any arbitrary test vector $x \in \mathbb{R}^d$ (not necessarily in $\operatorname{row}(X)$):
\begin{enumerate}[leftmargin=1.5em]
  \item Every posterior class mean satisfies $\mu_k = \mu_{k,\parallel} Q + 0 \cdot Q_\perp$, and $\Psi$ is block-diagonal in $[Q; Q_\perp]$:
  \[
    \Psi = Q^\top \Psi_\parallel Q + Q_\perp^\top I_{d - r} Q_\perp,
    \qquad \log\det \Psi = \log\det \Psi_\parallel.
  \]
  \item Letting $z = Q x \in \mathbb{R}^r$ and $\|x_\perp\|^2 = \max(\|x\|_2^2 - \|z\|_2^2, 0)$, the exact quadratic form is
  \begin{equation}
    (x - \mu_k)^\top \Psi^{-1} (x - \mu_k) = (z - \mu_{k,\parallel})^\top \Psi_\parallel^{-1} (z - \mu_{k,\parallel}) + \|x_\perp\|^2.
    \label{eq:exact_quad}
  \end{equation}
  \item Substituting $\operatorname{df} = \nu - d + 1$, $a = \frac{1}{2}(\operatorname{df} + d)$, $d \log \frac{\kappa_k + 1}{\kappa_k \operatorname{df}}$, and Eq.~\eqref{eq:exact_quad} into Eq.~\eqref{eq:studentt_log} yields predictive probabilities strictly identical to dense $d$-dimensional NIW Bayes in $O(rd)$ memory and $O(r^3 + mrd)$ prediction time for $m$ test trials.
\end{enumerate}
\end{proposition}

\begin{proof}[Proof sketch]
Because $\mu_0 = 0$ and $Q_\perp x_i = 0$ for every calibration row $x_i$, class sample means $\bar{x}_k$, centered scatters $S_k$, and mean-shrinkage terms $\bar{x}_k \bar{x}_k^\top$ vanish on $\operatorname{span}(Q_\perp)$. Thus $\Psi$ equals $I_{d-r}$ on $\operatorname{span}(Q_\perp)$ and $\Psi_\parallel$ on $\operatorname{span}(Q)$, so $\det\Psi = \det\Psi_\parallel$ and $\|Q_\perp(x - \mu_k)\|_2^2 = \|x\|_2^2 - \|Q x\|_2^2$. In leave-fold-out cross-validation for $\kappa_0$, held-out calibration trials lie in $\operatorname{row}(X)$ ($\|x_{\text{held},\perp}\|^2 = 0$), yet Eq.~\eqref{eq:studentt_log} must keep the full ambient dimension $d$ in $a = \frac{1}{2}(\text{df}+d)$ and $d\log\frac{\kappa_k + 1}{\kappa_k \text{df}}$ to preserve exact fold likelihoods.
\end{proof}

\paragraph{Discounted Incremental Updates with Forgetting and Fractional Weights.}
When a new labelled batch $(X_{\text{new}}, y_{\text{new}})$ arrives with recency factor $\lambda \in (0, 1]$ and observation weight $w \in (0, 1]$, we extract $X_\perp = X_{\text{new}} - (X_{\text{new}} Q^\top) Q$, compute an orthonormal extension $Q_{\text{ext}} \in \mathbb{R}^{r_{\text{ext}} \times d}$ via two-pass QR re-orthogonalization, and zero-pad $\mu_{k,\parallel}$ / identity-pad $\Psi_\parallel \leftarrow \operatorname{diag}(\Psi_\parallel, I_{r_{\text{ext}}})$. Before incorporating the new batch ($n_{\text{new},k}$ samples per class), an exponentially discounted conjugate filter scales prior statistics toward their floors:
\begin{equation}
  \kappa_k \leftarrow \max(\lambda \kappa_k, \kappa_0), \quad
  \nu \leftarrow \max(\lambda \nu, \nu_0), \quad
  \Psi_\parallel \leftarrow \lambda \Psi_\parallel + (1-\lambda) I_r, \quad
  c_k^{\text{w}} \leftarrow \lambda c_k^{\text{w}},
\end{equation}
followed by power-likelihood batch updates ($\Delta \mu_k = \bar{z}_{\text{new},k} - \mu_{k,\parallel}$):
\begin{equation}
  \kappa_k' = \kappa_k + w n_{\text{new},k}, \quad
  \mu_{k,\parallel}' = \frac{\kappa_k \mu_{k,\parallel} + w n_{\text{new},k} \bar{z}_{\text{new},k}}{\kappa_k'}, \quad
  \Psi_\parallel' = \Psi_\parallel + w S_{\text{new},k,\parallel} + \frac{\kappa_k w n_{\text{new},k}}{\kappa_k'} \Delta\mu_k \Delta\mu_k^\top,
\end{equation}
with $\nu' = \nu + w \sum_k n_{\text{new},k}$ and Dirichlet counts $c_k^{\text{w}\prime} = c_k^{\text{w}} + w n_{\text{new},k}$. For $\lambda = w = 1$, this recursion is algebraically exact stationary NIW inference; for $\lambda < 1$, it serves as an exponentially forgetting PSD-preserving surrogate for non-stationary drift. Downcasting $Q$ to \texttt{float32} halves serialized profile size ($\max |\Delta p| < 10^{-5}$), and optional replay buffers can be capped or omitted for inference-only profiles.

\paragraph{Exact Bartlett Wishart Subspace Sampling.}
For epistemic uncertainty estimation (e.g., Bayesian Active Learning by Disagreement, BALD), full NIW sampling draws $\Sigma \sim \mathcal{IW}_d(\nu, \Psi)$ and $\mu_k \mid \Sigma \sim \mathcal{N}(\hat{\mu}_k, \Sigma/\kappa_k)$. Crucially, even when $\Psi$ is block-diagonal in $[Q; Q_\perp]$, the posterior covariance draw $\Sigma$ is \emph{not} block-diagonal ($\Sigma_{r\perp} \neq 0$), and the orthogonal block precision $\Omega_{\perp\perp}$ follows $\mathcal{W}(\nu, I)$ rather than $d_\perp$ identical scalar inverse-$\chi^2$ marginals (whose exact 1D diagonal is $1/\chi^2_{\text{df}}$, not $\text{df}/\chi^2_{\text{df}}$). Let $\Psi_\parallel = L_\psi L_\psi^\top$ be the Cholesky factor of $\Psi_\parallel$, so $\Psi_\parallel^{-1} = L_\psi^{-\top} L_\psi^{-1}$. To sample exact log-likelihoods without $O(d^3)$ matrices, write the precision matrix $\Omega = \Sigma^{-1} \sim \mathcal{W}_d(\nu, \Psi^{-1})$ via a square-root factorization $\Omega = L_\Omega L_\Omega^\top$ over the orthonormal span $[Q; U_t; U_{\text{rem}}]$, where $X_\perp^\top = U_t^\top C_t^\top$ ($m_t \le \min(m, d_\perp)$) is the reduced QR of the $m$-trial query residual $X_\perp = X - (X Q^\top) Q$:
\begin{equation}
  L_\Omega = \begin{pmatrix} L_\psi^{-\top} B_{rr} & 0 & 0 \\ G_{tr} & B_{tt} & 0 \\ 0 & 0 & L_{\text{rem}} \end{pmatrix},
  \qquad
  L_\Omega^\top (x_i - \mu_k) = L_\Omega^\top (x_i - \hat{\mu}_k) - \frac{1}{\sqrt{\kappa_k}} \eta_k,
\end{equation}
where $\eta_k \sim \mathcal{N}(0, I_d)$. On the active $(r + m_t)$ precision block, we sample lower-triangular Bartlett factors $B_{rr} B_{rr}^\top \sim \mathcal{W}_r(\nu, I_r)$ (giving $L_\psi^{-\top} B_{rr} B_{rr}^\top L_\psi^{-1} \sim \mathcal{W}_r(\nu, \Psi_\parallel^{-1})$), off-diagonal coupling $G_{tr} \sim \mathcal{N}(0, 1)^{m_t \times r}$, and residual factor $B_{tt} B_{tt}^\top \sim \mathcal{W}_{m_t}(\nu - r, I_{m_t})$. Thus $L_\Omega^\top$ applies $B_{rr}^\top L_\psi^{-1}(z_i - \hat{\mu}_{k,\parallel}) + G_{tr}^\top c_{i,t}$ on the top $r$ rows, while the $d_\perp - m_t$ unqueried directions contribute only $\|\eta_{k,\text{rem}}\|_2^2 / \kappa_k \sim \chi^2_{d_\perp - m_t} / \kappa_k$, independent of $x_i$. Because $L_\psi^{-\top}$ is upper-triangular and inactive coupling blocks ($G_{\text{rem},r}, G_{\text{rem},t}$) multiply zero query-residual coordinates in $[Q; U_t; U_{\text{rem}}]$, $L_\Omega$ is an exact right square-root factor on the query span rather than the full lower-triangular Cholesky factor of $\Omega$. Since $\nu \ge d+2$, $\nu - r - m_t + 1 = \text{df} \ge 3$ always holds cleanly. On $d=64, r=n=24, K=3$ ($N_{\text{test}}=32$, $S=1000$ draws), this exact subspace sampler matches dense \texttt{invwishart} BALD scores to $0.8490$ vs.\ $0.8544$ mean ($r = 0.9826$).

\paragraph{Dense $n \approx d$ Joint $(\kappa_0, \psi_{\text{scale}})$ Cross-Validation.}
While subspace mode ($d \ge 1024, d > 2n$) keeps $\Psi_0 = I_d$ by default for exactness (though rescaling $X / \sqrt{\psi_{\text{scale}}}$ mathematically preserves Proposition~\ref{prop:subspace} at $d \ge 1024$ as well), in the dense $n \approx d$ regime (e.g., $d \in [90, 768]$ with $n < 4d$) an unscaled identity scatter $\Psi_0 = I_d$ under-regularizes small Marchenko--Pastur sample eigenvalues. Using the scale equivalence $(X, \sqrt{\psi / \kappa_0}, \psi I_d) \equiv (X / \sqrt{\psi}, \sqrt{1/\kappa_0}, I_d)$, dense \texttt{LDA\_cv} jointly cross-validates both $\kappa_0$ and isotropic scatter scale $\psi_{\text{scale}} \in \{1.0\} \cup \{c \cdot \max(n\bar{\sigma}^2, 1)\}_{c \in \{0.1, 0.5, 2, 8\}}$ with a single QR decomposition when $n < d$.

\section{Token Pooling and Selective / Conformal Risk Gating}
\label{sec:pooling}

For 4D transformer outputs $T \in \mathbb{R}^{B \times C \times P \times D}$, global averaging \texttt{mean} maps to $\mathbb{R}^{B \times D}$, erasing contralateral motor topography ($\mathrm{C3}$ vs.\ $\mathrm{C4}$), while \texttt{flatten} maps to $\mathbb{R}^{B \times (C \cdot P \cdot D)}$ ($14{,}336\text{--}107{,}008$ features), spreading few calibration trials across arbitrary 1-second patch boundaries. Averaging solely across temporal patches (\texttt{patch\_mean}):
\begin{equation}
  \text{patch\_mean}(T) = \operatorname{vec}_{C, D}\!\left(\frac{1}{P} \sum_{p=1}^{P} T_{:, :, p, :}\right) \in \mathbb{R}^{B \times (C \cdot D)},
\end{equation}
preserves full channel identity while suppressing temporal patch noise at $P\times$ smaller dimension. Independently, \citet{sirca2026beyond} corroborate that weak frozen head-only performance across five EEG-FMs is largely a pooling artefact (mean-tile controls fail to match token flattening), and further show that physically removing dropped channels instead of zero-padding cuts accuracy loss by $2.4\text{--}4.1\times$ on variable-channel backbones---a property we support directly in our streaming runtime via \texttt{encode\_with\_channels} and \texttt{drop\_bad\_channels}.

\paragraph{Joint vs.\ Conditional Selective Risk and \textsc{RCPS-UCB}.}
We evaluate three distribution-free gates calibrated on held-out Session-2 trials $\mathcal{D}_2^{\text{gate}}$ (size $n_{\text{gate}}$) at nominal level $\alpha = 0.10$:
\begin{enumerate}[leftmargin=1.5em]
  \item \textbf{Marginal \texttt{RiskGate}:} Admits a command when $\hat{p}_{\text{top}} > \bar{p}$ (with no top tie), selecting $\bar{p}$ as the $(k+1)$-th largest top posterior among wrong unique-top trials in $\mathcal{D}_2^{\text{gate}}$, where $k = \lfloor \alpha(n_{\text{gate}} + 1) - 1 \rfloor$ (requiring feasibility floor $n_{\text{gate}} \ge \lceil 1/\alpha \rceil - 1$). Under exchangeability, this guarantees bounded \emph{joint} error risk across all trials:
  \begin{equation}
    R_{\text{joint}} = \mathbb{E}\!\left[\mathbf{1}\{\text{accepted} \land \hat{Y} \neq Y\}\right] \le \alpha.
  \end{equation}
  In BCI command interfaces, practitioners also care about the \emph{conditional} error rate among sent commands (\citealp{geifman2017selective}): $R_{\text{cond}} = \mathbb{P}(\hat{Y} \neq Y \mid \text{accepted}) = R_{\text{joint}} / \mathbb{P}(\text{accepted})$. Because selective acceptance is $<1$ (e.g., $0.38\text{--}0.48$ on MI), $R_{\text{joint}} \le 0.10$ permits $R_{\text{cond}} \approx 0.19\text{--}0.24$; we report \emph{both} quantities explicitly.
  \item \textbf{Finite-Sample \textsc{RCPS-UCB}} (\citealp{bates2021rcps}): To prevent per-subject joint risk exceedance when $n_{\text{gate}}$ is small ($40\text{--}124$ MI trials), we replace $\lfloor \alpha(n_{\text{gate}}+1)-1\rfloor$ with the largest $k$ whose one-sided $(1-\delta)$ Clopper--Pearson upper confidence bound satisfies $\operatorname{Beta}^{-1}(1-\delta; k+1, n_{\text{gate}}-k) \le \alpha$ ($\delta = 0.10$).
  \item \textbf{Randomized Split-Conformal Prediction Sets} (\citealp{angelopoulos2023conformal}): Target coverage $1-\alpha = 0.90$, measuring set sharpness via the decisive singleton rate.
\end{enumerate}

\section{Experimental Evaluation}
\label{sec:experiments}

All FM experiments evaluate frozen checkpoints (\textsc{UBM-Tiny}, \textsc{UBM-Base}, \textsc{REVE-Base}, \textsc{REVE-Large}) on real public EEG corpora ($53$ human subjects total), without synthetic augmentation. Throughout, BAcc denotes balanced accuracy. Paired statistical tests report exact two-sided Wilcoxon signed-rank $p$-values (exact enumeration $2/2^{n} = 1.16 \times 10^{-10}$ for $n=34$ without ties; asymptotic normal approximation noted only when ties occur) and $10{,}000$-resample $95\%$ bootstrap CIs. To avoid pseudoreplication, pooled few-shot statistics average metrics within each subject across the $6$ FM representations prior to paired testing ($n = 34$ independent subject means) alongside per-backbone tests ($n = 34$).

\subsection{Exactness and Scaling of QR-Subspace Bayes ($d = 192 \dots 107{,}008$)}

\begin{figure}[t]
\centering
\includegraphics[width=0.98\textwidth]{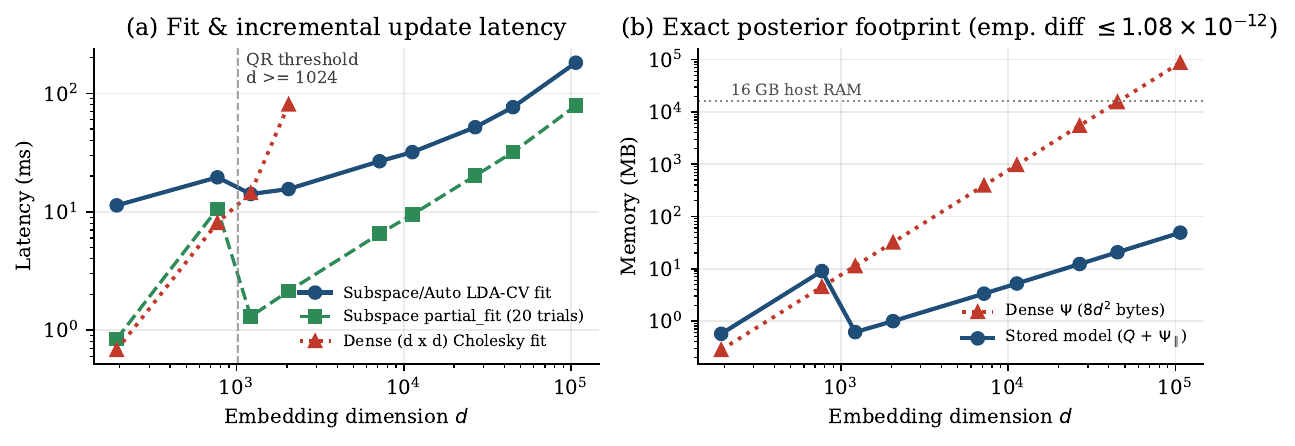}
\caption{Log--log scaling of BLAS-warmed latency and memory footprint from $d=192$ to $d=107{,}008$. Subspace Bayes matches dense Cholesky predictions to $\le 1.08\times 10^{-12}$ where dense fits ($d \le 2{,}048$) and executes algebraically identically up to $d=107{,}008$ under $50\text{ MB}$.}
\label{fig:scaling}
\end{figure}

Table~\ref{tab:scaling} and Figure~\ref{fig:scaling} measure median warmed-up runtime ($5$ repeats for $d \le 26{,}752$, $3$ for $d \ge 45{,}056$ after $3$ Basic Linear Algebra Subprograms (BLAS) warmup passes), parameter memory, and exact probability deviation vs.\ dense $(d,d)$ Cholesky ($n_{\text{cal}}=40$, $K=4$, $+20$ \texttt{partial\_fit} trials with $\lambda=0.9, w=0.5$). Empirical deviation stays at machine precision ($\le 1.08 \times 10^{-12}$) across all $d \le 2{,}048$ where dense Cholesky fits cleanly; at $d = 107{,}008$ (\textsc{REVE-Large} flattened on $22\text{ ch} \times 4\text{ patches}$), dense $\Psi$ requires $87.36\text{ GB}$ whereas exact QR-subspace Bayes executes in $181.6\text{ ms}$ fit and $78.6\text{ ms}$ update using $49.04\text{ MB}$ ($1{,}781\times$ compression).

\begin{table}[t]
\centering
\caption{Warmed-up median latency (ms), parameter memory (MB), and exact parity against dense $(d,d)$ Cholesky ($n_{\text{cal}}=40$, $K=4$, $+20$ \texttt{partial\_fit} trials). Subspace mode activates automatically at $d \ge 1024, d > 2n$.}
\label{tab:scaling}
\footnotesize
\setlength{\tabcolsep}{4.5pt}
\resizebox{\textwidth}{!}{%
\begin{tabular}{@{}rccrrrrrr@{}}
\toprule
$d$ & Subspace & Fit (ms) & Update (ms) & Predict (ms) & Dense Fit (ms) & Model MB & Dense $\Psi$ MB & Max $|\Delta p_{\text{pf}}|$ \\
\midrule
192 & No & 11.3 & 0.8 & 1.1 & 0.7 & 0.57 & 0.3 & --- \\
768 & No & 19.5 & 10.6 & 19.5 & 7.9 & 9.02 & 4.5 & --- \\
1{,}216 & Yes & 14.1 & 1.3 & 0.6 & 14.4 & 0.61 & 11.3 & $5.61\times 10^{-13}$ \\
2{,}048 & Yes & 15.5 & 2.1 & 0.7 & 82.8 & 0.99 & 32.0 & $1.08\times 10^{-12}$ \\
7{,}168 & Yes & 26.7 & 6.5 & 1.6 & --- & 3.34 & 392.0 & --- \\
11{,}264 & Yes & 31.9 & 9.5 & 2.4 & --- & 5.21 & 968.0 & --- \\
26{,}752 & Yes & 51.8 & 20.1 & 4.8 & --- & 12.30 & 5{,}460.1 & --- \\
45{,}056 & Yes & 76.4 & 31.9 & 10.6 & --- & 20.68 & 15{,}488.0 & --- \\
107{,}008 & Yes & 181.6 & 78.6 & 19.6 & --- & 49.04 & 87{,}362.0 & --- \\
\bottomrule
\end{tabular}}
\end{table}

\subsection{Few-Shot MI: Pooling vs.\ \texttt{flatten}/PCA, Tuned Probes, and Classical 8--30 Hz}
\label{sec:exp_mi}

We benchmark $34$ subjects across four public multi-session corpora from Mother of All BCI Benchmarks (MOABB; \citealp{jayaram2018moabb}): \textbf{BNCI2014-001} ($n=9$, 4 classes, 22 ch; \citealp{tangermann2012review}), \textbf{Zhou2016} ($n=4$, 3 classes, 14 ch; \citealp{zhou2016complete}), \textbf{BNCI2015-001} ($n=12$, 2 classes, 13 ch; \citealp{schlogl2005bnci2015}), and \textbf{BNCI2014-004} ($n=9$, 2 classes, 3 ch; \citealp{leeb2007bci2b}). For FMs, epochs are filtered broadband ($0.5\text{--}45\text{ Hz}$, $200\text{ Hz}$). Class-balanced calibration slices of size $\{20, 40, 80\}$ are drawn from Session~1 across \textbf{5 random seeds} ($\{42,\dots,46\}$, averaged within each subject before paired testing) and evaluated on all subsequent sessions ($\text{Session } 2+$); raw encoder \texttt{flatten}, \texttt{Probit}, and \textsc{T3A} are reported on \texttt{seed=42}. We compare \texttt{Default LDA}, \texttt{CORAL + LDA\_cv} (40 unlabelled Session-2 trials, $d \le 2048$), \textsc{T3A} (40 Session-2 trials), \texttt{Probit}, \texttt{LinearProbe(C=0.1)}, a fair tuned \texttt{LinearProbe(CV+TScale)} (4-fold CV over $C \in \{10^{-3}, \dots, 10\}$ + out-of-fold Temperature Scaling), \texttt{PCA} ($\min(n-1, 32)$ components + \texttt{LDA\_cv}), full flattened \texttt{QR-LDA\_cv} ($d$ up to $107{,}008$), and \texttt{patch\_mean + QR-LDA\_cv}. We also run canonical $8\text{--}30\text{ Hz}$ \textsc{CSP} ($\le 6$ OAS filters + \texttt{LDA\_cv}; \citealp{blankertz2008csp}), Riemannian Tangent Space (\textsc{TS}, OAS covariances; \citealp{barachant2012riemannian}) with joint-$(\kappa_0, \psi_{\text{scale}})$ \texttt{LDA\_cv} or \texttt{LR}, and session-wise Euclidean Alignment (\textsc{EA+TS+LDA\_cv}; \citealp{he2019ea}).

\begin{figure}[t]
\centering
\includegraphics[width=0.98\textwidth]{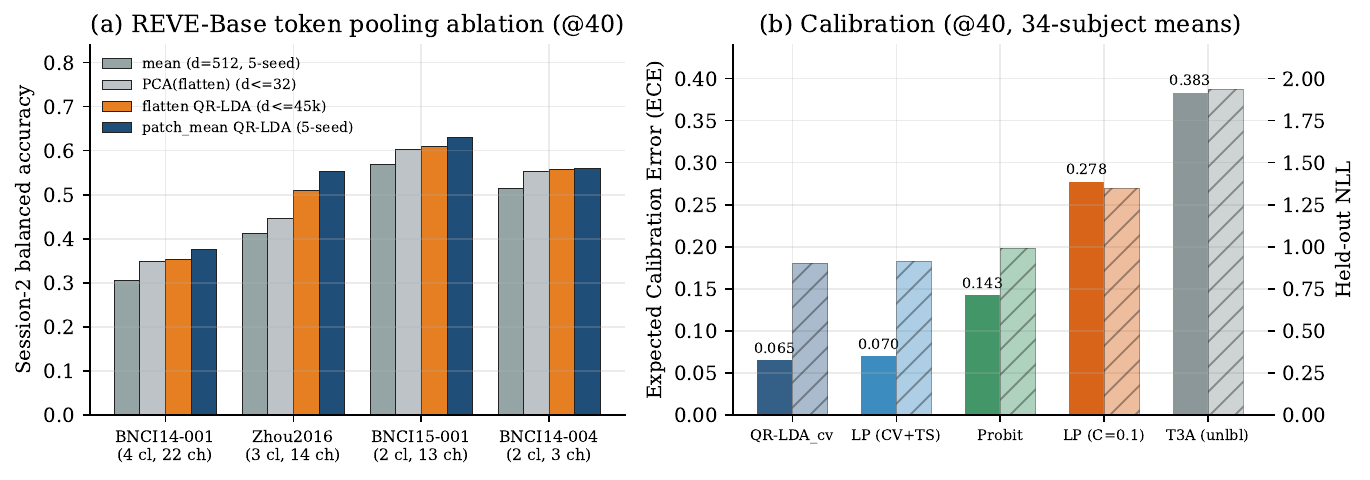}
\caption{(a) Token pooling ablation on \textsc{REVE-Base} at $@40$ (5-seed \texttt{mean}/\texttt{patch\_mean}, \texttt{seed=42} \texttt{flatten}/\texttt{PCA(flatten)}). (b) Subject-averaged calibration ($n=34$ means at $@40$, 5-seed \texttt{QR-LDA\_cv}/\texttt{LP}): \texttt{QR-LDA\_cv} matches tuned+temperature-scaled \texttt{LP (CV+TScale)} without inner CV loops.}
\label{fig:pooling}
\end{figure}

\paragraph{\texttt{patch\_mean} beats \texttt{mean}, full \texttt{flatten}, and \textsc{PCA}.}
Across 5 seeds at $@40$ (Table~\ref{tab:mi_pooled}, Figure~\ref{fig:pooling}a), \texttt{patch\_mean} beats global \texttt{mean} in \textbf{$34/34$ subjects} on both \textsc{REVE-Base} ($+6.90\text{ pp}$ [$+5.25, +8.60$], exact $p=1.16\times 10^{-10}$) and \textsc{REVE-Large} ($+7.49\text{ pp}$ [$+5.78, +9.30$], exact $p=1.16\times 10^{-10}$), widening to $+9.06\text{ pp}$ and $+9.67\text{ pp}$ at $@80$ ($34/34$). On \texttt{seed=42}, \texttt{patch\_mean} also beats full flattened \texttt{QR-LDA\_cv} while running $2\text{--}3\times$ faster: $+2.53\text{ pp}$ on \textsc{REVE-Base} at $@40$ ($23/34$, $p=0.0011$) and $+2.14\text{ pp}$ at $@80$ ($p=0.0058$), and $+2.32\text{ pp}$ / $+2.60\text{ pp}$ on \textsc{REVE-Large} ($p=0.0075$ / $0.0037$). Compressing \texttt{patch\_mean} with \texttt{PCA} ($d \le 32$, 5 seeds) ties in accuracy at $@20$ ($p \ge 0.465$) yet suffers severe low-shot miscalibration ($\mathrm{ECE}=0.323\text{--}0.324$ vs.\ $0.065\text{--}0.081$), then trails significantly at $@40$ ($-0.48\text{ to }-0.51\text{ pp}$, $p \le 0.0056$) and $@80$ ($-2.59\text{ pp}$, $27/34$, $p=2.83\times 10^{-6}$ on \textsc{REVE-Base}; $-3.01\text{ pp}$, $31/34$, $p=8.15\times 10^{-9}$ on \textsc{REVE-Large}).

\paragraph{Calibration vs.\ tuned + temperature-scaled linear probes.}
Using 5-seed $n=34$ subject means across the $6$ FM representations at $@40$ (Figure~\ref{fig:pooling}b), \texttt{QR-LDA\_cv} matches fixed \texttt{LinearProbe(C=0.1)} in accuracy ($0.4927$ vs.\ $0.4920$, $p=0.313$) while slashing ECE ($0.0652$ vs.\ $0.2776$, $32/34$, $p=5.82\times 10^{-10}$), and outperforms \texttt{seed=42} unsupervised \textsc{T3A} ($0.4378$, $32/34$, $p=5.20\times 10^{-8}$) and $40$-trial target \textsc{CORAL} ($\mathrm{ECE}=0.1547$ on $d\le 2048$). Adding 4-fold CV over $C$ plus out-of-fold Temperature Scaling (\texttt{LP (CV+TScale)}) cures logistic probe miscalibration ($\mathrm{ECE}=0.0699$, statistically tied with \texttt{QR-LDA\_cv}'s $0.0652$, $p=0.168$), while \texttt{QR-LDA\_cv} retains higher pooled accuracy ($0.4927$ vs.\ $0.4891$, $21/34$, $p=0.012$) in a single closed-form pass without inner hyperparameter sweeps and with exact online \texttt{partial\_fit}.

\paragraph{Honest comparison with classical $8\text{--}30\text{ Hz}$ BCI pipelines.}
Table~\ref{tab:classical_mi} and Figure~\ref{fig:classical_balora}(a) report 5-seed few-shot ($@20/@40/@80$) and Day-2 classical baselines: on narrowband MI, \textsc{CSP+LDA\_cv} ($0.6500$ at $@40$, $0.7316$ on Day-2) and \textsc{TS+LR} ($0.6527$ at $@40$, $0.7399$ on Day-2) still outperform frozen general-purpose FMs ($0.5350$ at $@40$, $0.6650$ on Day-2). Crucially, with an unscaled $\Psi_0 = I_d$ prior, covariance inversion exhibits a known $n \approx d$ double-descent dip at $@80$ on 13--14ch \textsc{TS+LDA\_cv} ($0.6052$; Day-2 $0.6475$). Enabling dense joint $(\kappa_0, \psi_{\text{scale}})$ CV completely eliminates that dip: \textsc{TS+LDA\_cv} rises to $0.6785$ at $@80$ ($\mathrm{ECE}=0.0869$ vs.\ $0.1167$ for \textsc{TS+LR(C=0.1)}) and reaches \textbf{$0.7491$} on Day-2 via incremental \texttt{partial\_fit} (ahead of both \textsc{CSP}, $p=0.051$, and full S1+S2 \textsc{TS+LR(CV+TScale)} refit, $p=0.172$).

\begin{table}[t]
\centering
\caption{Pooled 34-subject MI performance across budgets $\{20, 40, 80\}$ on FM representations (\textbf{5-seed means} over $\{42\dots46\}$ for \texttt{LDA\_cv}, \texttt{LP}, and \texttt{PCA(pm)}; \texttt{seed=42} for \texttt{Probit}, \texttt{T3A}, \texttt{flatten}, and \texttt{PCA(flatten)}). \texttt{patch\_mean} outperforms \texttt{mean}, \texttt{PCA} (at $@40\text{--}@80$ and low-shot calibration), and full \texttt{flatten}; \texttt{QR-LDA\_cv} reaches the calibrated \texttt{LP (CV+TScale)} frontier without inner CV loops.}
\label{tab:mi_pooled}
\footnotesize
\setlength{\tabcolsep}{4pt}
\resizebox{\textwidth}{!}{%
\begin{tabular}{@{}llccccccccc@{}}
\toprule
Backbone / Pool & Method & \multicolumn{3}{c}{Balanced Accuracy $\uparrow$} & \multicolumn{3}{c}{ECE $\downarrow$} & \multicolumn{3}{c}{NLL $\downarrow$} \\
\cmidrule(lr){3-5}\cmidrule(lr){6-8}\cmidrule(lr){9-11}
 & & @20 & @40 & @80 & @20 & @40 & @80 & @20 & @40 & @80 \\
\midrule
\textsc{UBM-Tiny} ($192$) & \texttt{LDA\_cv} & 0.4527 & \textbf{0.4682} & \textbf{0.5023} & 0.0911 & 0.0706 & 0.0615 & 0.9677 & 0.9289 & \textbf{0.8968} \\
 & \texttt{LP (C=0.1)} / \texttt{LP (CV+TScale)} & \textbf{0.4533} / 0.4506 & 0.4674 / 0.4623 & 0.4972 / 0.4864 & 0.2625 / \textbf{0.0711} & 0.2768 / \textbf{0.0655} & 0.2503 / \textbf{0.0586} & 1.2629 / \textbf{0.9606} & 1.3301 / \textbf{0.9272} & 1.2528 / 0.9038 \\
 & Probit (\texttt{s42}) & 0.4546 & 0.4706 & 0.5025 & 0.1699 & 0.2076 & 0.2217 & 1.0472 & 1.1508 & 1.2380 \\
\midrule
\textsc{UBM-Base} ($768$) & \texttt{LDA\_cv} & 0.4831 & 0.5006 & \textbf{0.5329} & 0.0789 & \textbf{0.0654} & 0.0678 & 0.9475 & 0.8954 & 0.8686 \\
 & \texttt{LP (C=0.1)} / \texttt{LP (CV+TScale)} & 0.4866 / \textbf{0.4868} & 0.5006 / \textbf{0.5039} & 0.5310 / 0.5254 & 0.2830 / \textbf{0.0748} & 0.3022 / 0.0711 & 0.2900 / \textbf{0.0599} & 1.3611 / \textbf{0.9335} & 1.4688 / \textbf{0.8952} & 1.4530 / \textbf{0.8648} \\
 & Probit (\texttt{s42}) & 0.4914 & 0.5082 & 0.5392 & 0.1258 & 0.1541 & 0.1622 & 0.9488 & 0.9765 & 1.0101 \\
\midrule
\textsc{REVE-Base} \texttt{mean} & \texttt{LDA\_cv} & \textbf{0.4492} & 0.4660 & 0.4862 & 0.0840 & \textbf{0.0638} & \textbf{0.0531} & \textbf{0.9657} & \textbf{0.9264} & \textbf{0.8984} \\
 & \texttt{LP (C=0.1)} / \texttt{LP (CV+TScale)} & 0.4484 / 0.4485 & \textbf{0.4671} / 0.4612 & \textbf{0.4863} / 0.4789 & 0.2644 / \textbf{0.0754} & 0.2834 / 0.0683 & 0.2901 / 0.0590 & 1.2665 / 0.9708 & 1.3607 / 0.9346 & 1.4003 / 0.9092 \\
\midrule
\textsc{REVE-Base} \texttt{flatten} & \texttt{QR-LDA\_cv} ($d\le 45\text{k}$, \texttt{s42}) & 0.4812 & 0.5157 & 0.5590 & \textbf{0.0581} & 0.0774 & 0.0701 & 0.9122 & 0.8983 & 0.8475 \\
 & \texttt{PCA} ($d\le 32$) + \texttt{LDA\_cv} (\texttt{s42}) & 0.4811 & 0.5038 & 0.5170 & 0.3176 & 0.1183 & \textbf{0.0527} & 1.5244 & 1.0235 & 0.8723 \\
\midrule
\textsc{REVE-Base} \texttt{patch\_mean} & \texttt{QR-LDA\_cv} & 0.5007 & \textbf{0.5350} & \textbf{0.5768} & \textbf{0.0812} & \textbf{0.0679} & 0.0701 & \textbf{0.9154} & \textbf{0.8656} & \textbf{0.8207} \\
 & \texttt{PCA} ($d\le 32$) + \texttt{LDA\_cv} & \textbf{0.5009} & 0.5301 & 0.5509 & 0.3237 & 0.1185 & \textbf{0.0607} & 1.6079 & 0.9775 & 0.8355 \\
 & \texttt{LP (C=0.1)} / \texttt{LP (CV+TScale)} & 0.5001 / 0.4968 & 0.5322 / 0.5292 & 0.5745 / 0.5709 & 0.2197 / 0.1066 & 0.2330 / 0.0799 & 0.2271 / 0.0732 & 1.1390 / 0.9774 & 1.1731 / 0.8904 & 1.1502 / 0.8326 \\
 & Probit / T3A (\texttt{s42}) & 0.5002 / 0.4285 & 0.5348 / 0.4363 & 0.5735 / 0.4512 & 0.0844 / 0.3802 & 0.0989 / 0.3681 & 0.1036 / 0.3390 & 0.9024 / 1.6969 & 0.8823 / 1.6666 & 0.8429 / 1.5907 \\
\midrule
\textsc{REVE-Large} \texttt{mean} & \texttt{LDA\_cv} & \textbf{0.4426} & 0.4558 & 0.4793 & \textbf{0.0674} & \textbf{0.0531} & 0.0528 & \textbf{0.9575} & \textbf{0.9263} & \textbf{0.9108} \\
 & \texttt{LP (C=0.1)} / \texttt{LP (CV+TScale)} & 0.4411 / 0.4412 & \textbf{0.4559} / 0.4511 & \textbf{0.4812} / 0.4727 & 0.2893 / 0.0679 & 0.3185 / 0.0580 & 0.3247 / \textbf{0.0483} & 1.3452 / 0.9684 & 1.5090 / 0.9338 & 1.6110 / 0.9126 \\
\midrule
\textsc{REVE-Large} \texttt{flatten} & \texttt{QR-LDA\_cv} ($d\le 107\text{k}$, \texttt{s42}) & 0.4687 & 0.5083 & 0.5520 & \textbf{0.0584} & 0.0807 & 0.0727 & 0.9178 & 0.9103 & 0.8605 \\
 & \texttt{PCA} ($d\le 32$) + \texttt{LDA\_cv} (\texttt{s42}) & 0.4684 & 0.4866 & 0.5044 & 0.3065 & 0.0961 & \textbf{0.0501} & 1.4478 & 0.9772 & 0.8905 \\
\textsc{REVE-Large} \texttt{patch\_mean} & \texttt{QR-LDA\_cv} & 0.4954 & \textbf{0.5308} & \textbf{0.5760} & \textbf{0.0648} & \textbf{0.0708} & 0.0752 & \textbf{0.9045} & \textbf{0.8757} & 0.8288 \\
 & \texttt{PCA} ($d\le 32$) + \texttt{LDA\_cv} & \textbf{0.4958} & 0.5257 & 0.5459 & 0.3231 & 0.1080 & \textbf{0.0538} & 1.5888 & 0.9505 & 0.8384 \\
 & \texttt{LP (C=0.1)} / \texttt{LP (CV+TScale)} & 0.4952 / 0.4941 & 0.5290 / 0.5268 & 0.5756 / 0.5725 & 0.2396 / 0.0992 & 0.2516 / 0.0763 & 0.2424 / 0.0643 & 1.1920 / 0.9717 & 1.2486 / 0.8839 & 1.2297 / \textbf{0.8262} \\
\bottomrule
\end{tabular}}
\end{table}

\begin{table}[t]
\centering
\caption{Complete classical $8\text{--}30\text{ Hz}$ BCI baselines vs.\ frozen FMs across $34$ MI subjects (5-seed means for $@20/@40/@80$, full Day-2 adaptation: \texttt{partial\_fit} (PF) for LDA heads vs.\ full S1+S2 refit for \textsc{TS+LR}; \textsc{EA+TS+LDA\_cv} is retained at unscaled $I_d$, \texttt{seed=42} as a legacy reference). Joint $(\kappa_0, \psi_{\text{scale}})$ CV removes the $n \approx d$ dip of \textsc{TS+LDA\_cv}.}
\label{tab:classical_mi}
\footnotesize
\setlength{\tabcolsep}{4.5pt}
\resizebox{\textwidth}{!}{%
\begin{tabular}{@{}lccccccccc@{}}
\toprule
Pipeline & \multicolumn{4}{c}{Balanced Accuracy $\uparrow$} & \multicolumn{4}{c}{ECE $\downarrow$} & Day-2 \\
\cmidrule(lr){2-5}\cmidrule(lr){6-9}
 & @20 & @40 & @80 & Day-2 & @20 & @40 & @80 & Day-2 & \textsc{RCPS} Acc / Wr / Cond.\ Err \\
\midrule
\textsc{CSP + LDA\_cv} ($8\text{--}30\text{ Hz}$, PF) & \textbf{0.6236} & 0.6500 & \textbf{0.6874} & 0.7316 & 0.1689 & 0.1374 & 0.1038 & 0.0837 & 0.5426 / 0.0691 / 16.0\% \\
\textsc{TS + LDA\_cv} (joint CV prior, PF) & 0.6102 & 0.6504 & 0.6785 & \textbf{0.7491} & 0.1130 & 0.0855 & 0.0869 & 0.0804 & \textbf{0.5743} / 0.0695 / \textbf{15.2\%} \\
\textsc{TS + LR} (@: $C=0.1$; Day-2: CV+TScale refit) & 0.6169 & \textbf{0.6527} & 0.6758 & 0.7399 & 0.1174 & 0.1130 & 0.1167 & \textbf{0.0790} & 0.5660 / 0.0746 / 15.7\% \\
\textsc{EA + TS + LDA\_cv} (unscaled $I_d$, \texttt{s42}) & 0.6126 & 0.6307 & 0.6392 & 0.6356 & 0.0801 & 0.0928 & 0.0968 & 0.1988 & 0.3879 / 0.0571 / --- \\
\midrule
\textsc{UBM-Base} + \texttt{LDA\_cv} & 0.4831 & 0.5006 & 0.5329 & 0.6072 & 0.0789 & \textbf{0.0654} & \textbf{0.0678} & 0.0829 & 0.3318 / 0.0655 / 26.1\% \\
\textsc{REVE-Base} \texttt{pm} + \texttt{QR-LDA\_cv} & 0.5007 & 0.5350 & 0.5768 & 0.6650 & 0.0812 & 0.0679 & 0.0701 & 0.0969 & 0.3737 / 0.0612 / 21.7\% \\
\textsc{REVE-Large} \texttt{pm} + \texttt{QR-LDA\_cv} & 0.4954 & 0.5308 & 0.5760 & 0.6633 & \textbf{0.0648} & 0.0708 & 0.0752 & 0.0931 & 0.3353 / \textbf{0.0478} / 18.0\% \\
\bottomrule
\end{tabular}}
\end{table}

\subsection{Night-1 $\to$ Night-2 Clinical Sleep Staging ($19$ Paired Nights, Sleep-EDF)}

\begin{figure}[t]
\centering
\includegraphics[width=0.98\textwidth]{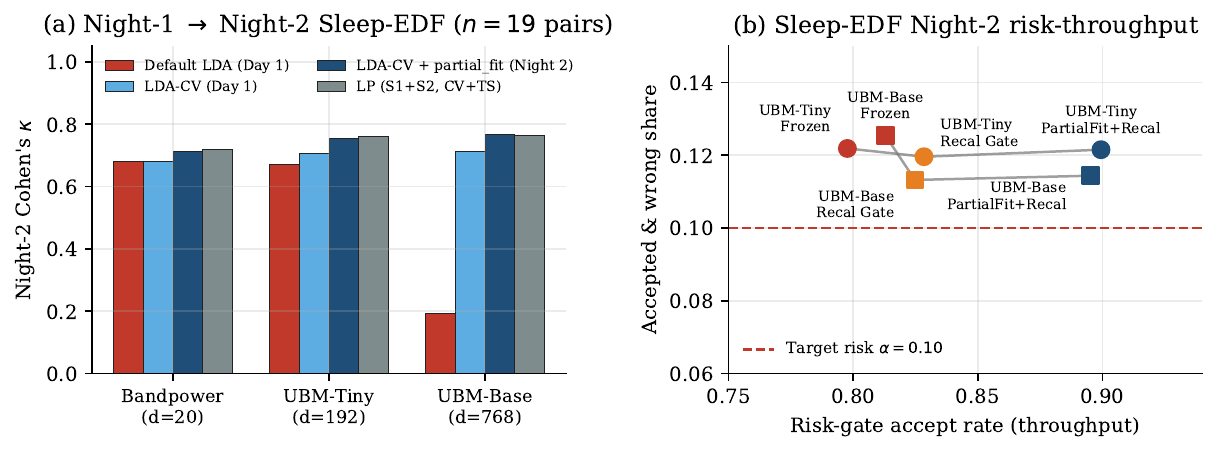}
\caption{(a) Sleep-EDF Night-1 $\to$ Night-2 agreement ($n=19$ pairs). (b) Night-2 \texttt{partial\_fit} + gate recalibration raises accepted throughput to ${\sim}90\%$ while approaching target joint risk $\alpha=0.10$.}
\label{fig:sleep}
\end{figure}

We evaluate $19$ two-night Sleep-EDF recordings ($38$ nights, $5$ stages, bipolar derivations \texttt{Fpz-Cz} and \texttt{Pz-Oz}, daytime wake trimmed; Night~1 $672\text{--}1{,}535$ epochs, median $1{,}004$; Night~2 $802\text{--}1{,}773$ epochs, median $1{,}092$; \citealp{kemp2000sleepedf}). Night~1 is split chronologically $80/20$ and Night~2 $20/20/60$ (\texttt{partial\_fit}/\texttt{gate}/\texttt{eval}). Table~\ref{tab:sleep} and Figure~\ref{fig:sleep} reveal four clear effects:
\begin{enumerate}[leftmargin=1.5em]
  \item \textbf{Why \texttt{Default LDA} collapses on \textsc{UBM-Base} even at $n_1 \approx 800 > d = 768$:} In $7/19$ pairs the $80\%$ Night-1 split gives $\text{dof} = n_1 - 5 < 768$ ($532\text{--}750$), triggering OAS shrinkage whose coefficient drops to $\hat{\rho} \approx 0.015$ due to spiked FM eigenvalues ($\lambda_{\max} \approx 55\text{--}130$), leaving null eigenvalues at $7.4 \times 10^{-3}$. In the remaining $12/19$ pairs ($\text{dof} \ge 768$), OAS shrinkage is disabled ($\hat{\rho} = 0$) and unshrunk $\hat{\Sigma}_W$ is still near-singular ($\lambda_{\min} \approx 10^{-7}$, condition number ${\sim}5.9\times 10^8$). Because \texttt{Default LDA} sets $\Psi_0 = \hat{\Sigma}_W$ without $+I_d$, Night-2 orthogonal shifts are amplified by $10^2\text{--}10^7\times$ inside Eq.~\eqref{eq:studentt_log}, causing the class-count prefactor $\frac{\kappa_k}{\kappa_k+1}$ (with $\kappa_0 = 0.05\,n_1$ and rare stage \texttt{N1}) to collapse predictions onto the smallest class ($\kappa = 0.1913$, $\mathrm{Cond.\ Err}=57.9\%$). Adding an isotropic $I_d$ floor in \texttt{LDA\_cv} with joint $(\kappa_0, \psi_{\text{scale}})$ CV completely cures this collapse, recovering $\kappa = 0.7135$ ($\Delta = +0.5222$ [$+0.4371, +0.6046$], $19/19$, $p = 3.81 \times 10^{-6}$, $\mathrm{ECE} = 0.0797$).
  \item \textbf{FM embeddings beat Bandpower and match full-retrain \texttt{LP (S1+S2, CV+TScale)}:} After Night-2 \texttt{partial\_fit} ($\lambda=0.95$), both \textsc{UBM-Tiny} ($\kappa = 0.7555$, $\mathrm{ECE} = 0.0496$) and \textsc{UBM-Base} ($\kappa = 0.7658$, $\mathrm{ECE} = 0.0688$) strongly beat classical $20$-feature \texttt{Bandpower} ($\kappa = 0.7139$; $p=9.65\times 10^{-4}$ for Tiny, $15/19$; $p=9.54\times 10^{-5}$ for Base, $17/19$). Crucially, with joint $(\kappa_0, \psi_{\text{scale}})$ CV fixing the $n \approx d$ regime ($d=768$), online \textsc{UBM-Base} \texttt{partial\_fit} matches full-retrain \texttt{LP (S1+S2, CV+TScale)} in agreement ($\kappa = 0.7658$ vs.\ $0.7643$, $p=0.595$) without keeping Night-1 arrays, and achieves slightly lower conditional error under \textsc{RCPS-UCB} ($10.36\%$ vs.\ $10.95\%$). On \textsc{UBM-Base}, tuning Temperature Scaling on Night-2 $\mathcal{D}_2^{\text{gate}}$ lowers apparent ECE vs.\ a disjoint $\mathcal{D}_1^{\text{val}}$ temperature ($0.0450$ vs.\ $0.0662$), while \textsc{RCPS-UCB} wrong share stays invariant ($0.0960$ vs.\ $0.0947$).
  \item \textbf{Zero-label Night-2 shifts:} Unsupervised mean centering (\texttt{mean\_align\_frozen}) lifts \textsc{UBM-Base} $\kappa$ from $0.7135$ to $0.7317$ ($12/19$, $p=0.134$) and \texttt{Bandpower} from $0.6798$ to $0.6931$ with zero labels, while \texttt{self\_gate\_pf} maintains $\kappa = 0.7122\text{--}0.7126$ with low conditional error ($11.2\text{--}11.8\%$ under RCPS).
  \item \textbf{Intra-night non-stationarity and \textsc{RCPS-UCB}:} Because sleep stages drift macro-temporally across the night (REM clustering late), marginal \texttt{RiskGate} meets $\le 0.10$ in only $31.6\text{--}57.9\%$ of pairs ($R_{\text{joint}} = 0.113\text{--}0.132$). Switching to \textsc{RCPS-UCB} ($\delta=0.10$) brings mean $R_{\text{joint}}$ below target ($0.0895$ Base, $0.0956$ Tiny; $63.2\text{--}68.4\%$ of pairs $\le 0.10$; $R_{\text{cond}} = 10.36\%\text{--}11.09\%$).
\end{enumerate}

\begin{table}[t]
\centering
\caption{Sleep-EDF Night-1 $\to$ Night-2 staging ($n=19$ paired subjects, $\alpha = 0.10$), updated with joint $(\kappa_0, \psi_{\text{scale}})$ CV. \texttt{Cond.\ Err} reports the per-subject mean selective error ($1 - \mathrm{Acc}\mid\mathrm{Accept}$), which can differ slightly from pooled $\mathrm{Joint\ Wr}/\mathrm{Accept}$. For \texttt{LP (CV+TScale)}, temperature scaling is shown on both Night-2 gate ($\mathcal{D}_2^{\text{g}}$) and disjoint Night-1 validation ($\mathcal{D}_1^{\text{v}}$).}
\label{tab:sleep}
\footnotesize
\setlength{\tabcolsep}{3.5pt}
\resizebox{\textwidth}{!}{%
\begin{tabular}{@{}llccccccccc@{}}
\toprule
Features & Method / Stage & $\kappa$ $\uparrow$ & Macro-$F_1$ $\uparrow$ & ECE $\downarrow$ & Accept $\uparrow$ & Joint Wr & Cond.\ Err & \textsc{RCPS} Acc / Wr / Cond.\ Err & Conf.\ Cov. \\
\midrule
Bandpower ($20$) & \texttt{Default LDA} (Day~1) & 0.6793 & 0.6588 & 0.0851 & 0.7912 & 0.1236 & 14.98\% & 0.7060 / 0.0925 / 12.46\% & --- \\
 & \texttt{LDA\_cv} (Day~1) & 0.6798 & 0.6587 & 0.0834 & 0.7912 & 0.1228 & 14.90\% & 0.7075 / \textbf{0.0931} / 12.49\% & 0.8915 \\
 & \texttt{mean\_align\_frozen} (0 lbl) & 0.6931 & 0.6672 & 0.0733 & 0.8209 & 0.1264 & 15.28\% & 0.7607 / 0.1032 / 13.37\% & --- \\
 & \texttt{LDA\_cv + recal\_gate} & 0.6798 & 0.6587 & 0.0834 & 0.8138 & 0.1287 & 15.74\% & 0.7590 / 0.1062 / 13.89\% & --- \\
 & \texttt{LDA\_cv + partial\_fit} & 0.7139 & 0.6877 & 0.0782 & 0.8572 & 0.1324 & 15.06\% & 0.7916 / 0.1049 / 12.85\% & 0.8976 \\
 & \texttt{LP (S1+S2, CV+TScale @ $\mathcal{D}_2^{\text{g}}$ / $\mathcal{D}_1^{\text{v}}$)} & \textbf{0.7197} & \textbf{0.6921} & \textbf{0.0493} / 0.0660 & \textbf{0.8725} / 0.8660 & 0.1313 / 0.1294 & 14.87\% / \textbf{14.74\%} & \textbf{0.7981} / 0.1005 / \textbf{12.32\%} & --- \\
\midrule
\textsc{UBM-Tiny} ($192$) & \texttt{Default LDA} (Day~1) & 0.6722 & 0.6756 & 0.1118 & 0.7923 & 0.1347 & 16.22\% & 0.7204 / 0.1086 / 14.28\% & 0.8947 \\
 & \texttt{LDA\_cv} (Day~1) & 0.7074 & 0.6835 & 0.0581 & 0.7977 & 0.1219 & 14.08\% & 0.7278 / 0.0930 / 11.78\% & 0.9126 \\
 & \texttt{mean\_align\_frozen} (0 lbl) & 0.7119 & 0.6904 & 0.0504 & 0.8448 & 0.1244 & 14.62\% & 0.7746 / 0.0962 / 12.27\% & --- \\
 & \texttt{self\_gate\_pf} (0 lbl, $w=.5$) & 0.7122 & 0.6819 & 0.0684 & 0.8324 & 0.1164 & 13.75\% & 0.7730 / 0.0929 / 11.84\% & --- \\
 & \texttt{LDA\_cv + recal\_gate} & 0.7074 & 0.6835 & 0.0581 & 0.8284 & 0.1196 & 14.34\% & 0.7625 / 0.0921 / 12.16\% & 0.9063 \\
 & \texttt{LDA\_cv + partial\_fit} & 0.7555 & 0.7214 & 0.0496 & \textbf{0.8994} & 0.1215 & 13.31\% & \textbf{0.8332} / 0.0956 / 11.09\% & 0.9079 \\
 & \texttt{LP (S1+S2, CV+TScale @ $\mathcal{D}_2^{\text{g}}$ / $\mathcal{D}_1^{\text{v}}$)} & \textbf{0.7597} & \textbf{0.7308} & \textbf{0.0378} / 0.0584 & 0.8883 / 0.8843 & 0.1144 / \textbf{0.1124} & 12.68\% / \textbf{12.49\%} & 0.8240 / \textbf{0.0886} / \textbf{10.41\%} & --- \\
\midrule
\textsc{UBM-Base} ($768$) & \texttt{Default LDA} (Day~1) & 0.1913 & 0.2854 & 0.3152 & 0.2147 & 0.0976 & 57.93\% & 0.1701 / 0.0704 / 56.55\% & 0.9078 \\
 & \texttt{LDA\_cv} (Day~1) & 0.7135 & 0.6855 & 0.0797 & 0.8129 & 0.1254 & 14.51\% & 0.7400 / 0.0957 / 12.24\% & 0.9077 \\
 & \texttt{mean\_align\_frozen} (0 lbl) & 0.7317 & 0.6954 & 0.0830 & 0.8465 & 0.1152 & 13.41\% & 0.7836 / 0.0923 / 11.48\% & --- \\
 & \texttt{self\_gate\_pf} (0 lbl, $w=.5$) & 0.7126 & 0.6764 & 0.0983 & 0.8180 & \textbf{0.1067} & 12.71\% & 0.7631 / \textbf{0.0882} / 11.20\% & --- \\
 & \texttt{LDA\_cv + recal\_gate} & 0.7135 & 0.6855 & 0.0797 & 0.8248 & 0.1132 & 13.47\% & 0.7715 / 0.0945 / 11.97\% & --- \\
 & \texttt{LDA\_cv + partial\_fit} & \textbf{0.7658} & 0.7252 & 0.0688 & 0.8954 & 0.1144 & \textbf{12.43\%} & 0.8358 / 0.0895 / \textbf{10.36\%} & 0.9078 \\
 & \texttt{LP (S1+S2, CV+TScale @ $\mathcal{D}_2^{\text{g}}$ / $\mathcal{D}_1^{\text{v}}$)} & 0.7643 & \textbf{0.7354} & \textbf{0.0450} / 0.0662 & \textbf{0.9100} / 0.9066 & 0.1200 / 0.1193 & 12.90\% / 12.85\% & \textbf{0.8510} / 0.0960 / 10.95\% & --- \\
\bottomrule
\end{tabular}}
\end{table}

\subsection{Day-2 Adaptation, Selective Risk, \textsc{RCPS-UCB}, and EEG BALD ($34$ MI Subjects)}

\begin{figure}[t]
\centering
\includegraphics[width=0.99\textwidth]{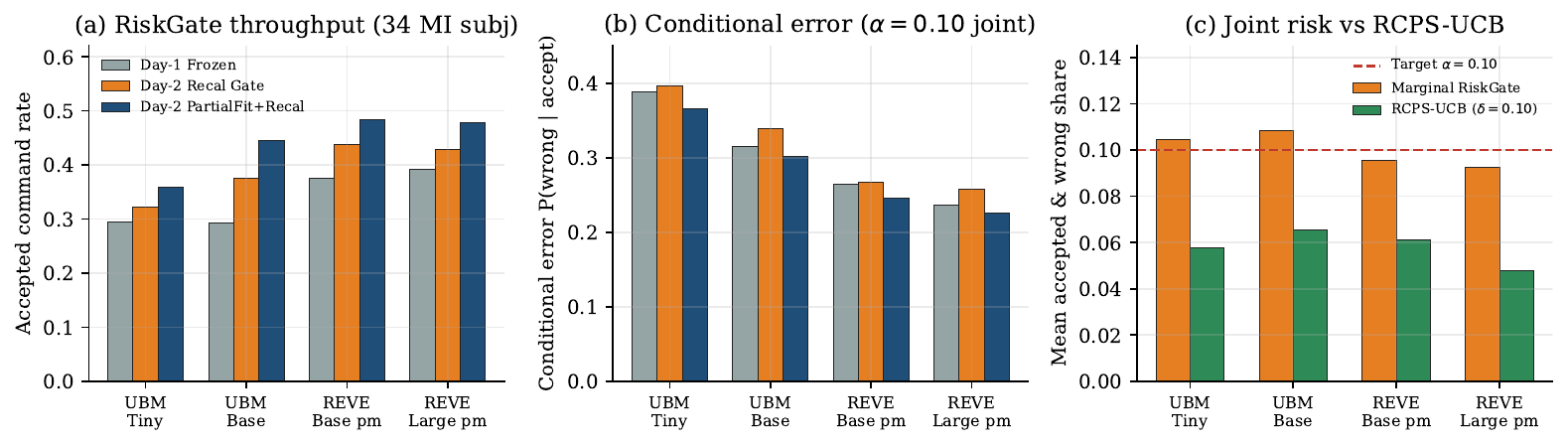}
\caption{Session-2 RiskGate throughput (a), conditional error among sent commands (b), and marginal RiskGate vs.\ finite-sample \textsc{RCPS-UCB} ($\delta=0.10$) joint wrong share (c) across 34 MI subjects ($\alpha=0.10$).}
\label{fig:day2}
\end{figure}

Under Session~1 ($75/25$) $\to$ Session~2 ($20/20/60$, $n_{\text{gate}} \in [40, 124]$) at $\alpha = 0.10$ (Table~\ref{tab:day2_mi}, Table~\ref{tab:day2_ablations}, Figure~\ref{fig:day2}), Day-1 gates under-accept valid commands ($29.4\%\text{--}39.1\%$). Adding \texttt{partial\_fit} ($\lambda=0.9$) and marginal Session-2 gate recalibration increases acceptance by $+6.4\text{ pp}$ (\textsc{UBM-Tiny}: $29.5\% \to 36.0\%$, $p=0.014$), $+8.7\text{ pp}$ (\textsc{REVE-Large}: $39.1\% \to 47.8\%$, $p=0.0159$), $+10.8\text{ pp}$ (\textsc{REVE-Base}: $37.6\% \to 48.4\%$, $p=5.8\times 10^{-4}$), and $+15.2\text{ pp}$ (\textsc{UBM-Base}: $29.4\% \to 44.6\%$, $p=3.89\times 10^{-5}$), while improving balanced accuracy across all four backbones ($+1.8\text{ to }+2.6\text{ pp}$).

\paragraph{Honest trade-offs: conditional error, \textsc{RCPS-UCB}, tuned \texttt{LinearProbe}, and zero-label drift.}
Table~\ref{tab:day2_ablations} completes all 4 backbones and highlights four practical realities:
\begin{enumerate}[leftmargin=1.5em]
  \item \textbf{Joint risk vs.\ conditional error:} While marginal \texttt{RiskGate} meets mean joint risk ($0.0925\text{--}0.1083$), per-subject conditional error among sent commands remains $22.6\%\text{--}36.6\%$. Tightening the threshold with \textsc{RCPS-UCB} ($\delta=0.10$) lifts per-subject joint-risk compliance ($\le 0.10$) from $55.9\text{--}64.7\%$ to \textbf{$79.4\text{--}88.2\%$} and lowers conditional error to $18.0\%\text{--}21.7\%$ on \textsc{REVE} (the $79.4\%$ realization on \textsc{UBM-Base}/\textsc{REVE-Base} against the nominal $90\%$ level reflects binomial sampling variance at $n=34$, roughly $2.1\text{ SE}$, alongside mild intra-session drift), at the explicit cost of lower acceptance ($33.5\%\text{--}37.4\%$ vs.\ $47.8\%\text{--}48.4\%$).
  \item \textbf{Online \texttt{partial\_fit} vs.\ full-retrain \texttt{LP (S1+S2, CV+TScale)}:} On \textsc{UBM-Tiny} and \textsc{UBM-Base}, online \texttt{partial\_fit} significantly outperforms full-retrain \texttt{LP (CV+TScale)} in accuracy ($0.5545$ vs.\ $0.5145$, $p=1.75\times 10^{-4}$; $0.6072$ vs.\ $0.5676$, $p=3.06\times 10^{-4}$) and ties on \textsc{REVE-Base} ($0.6650$ vs.\ $0.6567$, $p=0.308$) and \textsc{REVE-Large} ($0.6633$ vs.\ $0.6722$, $p=0.153$). Notice why \texttt{LP (CV+TScale)} drops below fixed \texttt{LP (C=0.1)} on \textsc{UBM-Tiny/Base} ($0.5145$ vs.\ $0.5543$; $0.5676$ vs.\ $0.6041$): internal 4-fold CV on mixed \texttt{S1+S2\_upd} selects regularization tuned for pooled folds that generalizes worse under cross-session shift. Moreover, tuning Temperature Scaling on $\mathcal{D}_2^{\text{gate}}$ lowers apparent \texttt{LP} ECE ($0.0714$ vs.\ $0.0951$ on \textsc{REVE-Base} with disjoint $\mathcal{D}_1^{\text{val}}$), whereas \texttt{RiskGate}/\textsc{RCPS} wrong shares stay virtually unchanged ($\le 0.12\text{ pp}$ difference).
  \item \textbf{Zero-label self-gate drift vs.\ mean centering on MI:} Running Day-1 \texttt{RiskGate} pseudo-labels on shifted Day-2 MI trials degrades accuracy ($0.6410 \to 0.6257$ on \textsc{REVE-Base}, $p=0.0015$; $0.6419 \to 0.6248$ on \textsc{REVE-Large}, $p=0.0051$) due to confirmation drift; unsupervised mean centering (\texttt{mean\_align\_frozen}) avoids head drift ($0.6452$ and $0.6426$) and \texttt{mean\_align\_pf} lowers \textsc{REVE-Large} ECE ($0.0931 \to 0.0867$).
  \item \textbf{Real EEG BALD selective rejection:} Across $34$ MI subjects on 40-shot \textsc{REVE-Base} \texttt{patch\_mean}, rejecting the top $40\%$ highest exact Bartlett BALD trials via the exact subspace sampler improves retained accuracy from $0.5410$ to $0.5569$ ($p=0.0077$, $0.5686$ at $60\%$) at $S=32$ draws, and strengthens markedly once Monte Carlo variance is reduced at $S=256$ draws to \textbf{$0.5728$} ($+3.18\text{ pp}$, $p=1.0\times 10^{-4}$; $0.5912$ at $60\%$; error-detection AUROC $0.569$), approaching total predictive entropy ($0.5787$ at $40\%$, $p=1.71\times 10^{-6}$, $0.6037$ at $60\%$; AUROC $0.581$) while cleanly isolating epistemic subspace uncertainty.
\end{enumerate}

\begin{table}[t]
\centering
\caption{Session-2 adaptation and selective gating across $34$ MI subjects ($\alpha = 0.10$), distinguishing joint risk (\texttt{Joint Wr}) from per-subject conditional error among sent commands (\texttt{Cond.\ Err}). \textsc{UBM-Tiny/Base} updated with joint $(\kappa_0, \psi_{\text{scale}})$ CV.}
\label{tab:day2_mi}
\footnotesize
\setlength{\tabcolsep}{4pt}
\resizebox{\textwidth}{!}{%
\begin{tabular}{@{}llccccccc@{}}
\toprule
Model & Arm & BAcc $\uparrow$ & ECE $\downarrow$ & Accept $\uparrow$ & Joint Wr & Cond.\ Err & \textsc{RCPS} Acc / Wr / Cond.\ Err \\
\midrule
\textsc{UBM-Tiny} ($192$) & \texttt{day1\_frozen} & 0.5368 & \textbf{0.0667} & 0.2952 & 0.0938 & 38.9\% & 0.1547 / \textbf{0.0393} / 35.9\% \\
 & \texttt{day2\_recal\_gate} & 0.5368 & \textbf{0.0667} & 0.3220 & 0.1004 & 39.7\% & 0.2098 / 0.0557 / 38.1\% \\
 & \texttt{day2\_partial\_fit} & \textbf{0.5545} & 0.0849 & \textbf{0.3596} & 0.1047 & \textbf{36.6\%} & \textbf{0.2510} / 0.0577 / \textbf{31.7\%} \\
\midrule
\textsc{UBM-Base} ($768$) & \texttt{day1\_frozen} & 0.5809 & \textbf{0.0722} & 0.2937 & \textbf{0.0670} & 31.5\% & 0.1645 / \textbf{0.0306} / 26.6\% \\
 & \texttt{day2\_recal\_gate} & 0.5809 & \textbf{0.0722} & 0.3749 & 0.1022 & 33.9\% & 0.2550 / 0.0547 / 31.1\% \\
 & \texttt{day2\_partial\_fit} & \textbf{0.6072} & 0.0829 & \textbf{0.4457} & 0.1083 & \textbf{30.2\%} & \textbf{0.3318} / 0.0655 / \textbf{26.1\%} \\
\midrule
\textsc{REVE-Base} \texttt{pm} & \texttt{day1\_frozen} & 0.6410 & 0.0985 & 0.3762 & \textbf{0.0761} & 26.5\% & 0.2568 / \textbf{0.0405} / 24.1\% \\
 & \texttt{day2\_recal\_gate} & 0.6410 & 0.0985 & 0.4381 & 0.0977 & 26.8\% & 0.3199 / 0.0608 / 25.1\% \\
 & \texttt{day2\_partial\_fit} & \textbf{0.6650} & \textbf{0.0969} & \textbf{0.4841} & 0.0955 & \textbf{24.6\%} & \textbf{0.3737} / 0.0612 / \textbf{21.7\%} \\
\midrule
\textsc{REVE-Large} \texttt{pm} & \texttt{day1\_frozen} & 0.6419 & 0.1030 & 0.3911 & \textbf{0.0741} & 23.6\% & 0.2454 / \textbf{0.0343} / \textbf{16.4\%} \\
 & \texttt{day2\_recal\_gate} & 0.6419 & 0.1030 & 0.4285 & 0.0945 & 25.8\% & 0.2959 / 0.0509 / 21.0\% \\
 & \texttt{day2\_partial\_fit} & \textbf{0.6633} & \textbf{0.0931} & \textbf{0.4781} & 0.0925 & \textbf{22.6\%} & \textbf{0.3353} / 0.0478 / 18.0\% \\
\bottomrule
\end{tabular}}
\end{table}

\begin{table}[t]
\centering
\caption{Complete Day-2 controls across all $4$ FMs ($34$ MI subjects): zero-label updates, matched-budget \texttt{LP (S1+S2, C=0.1 / CV+TScale)}, and marginal \texttt{RiskGate} (RG) vs.\ \textsc{RCPS-UCB} ($\delta=0.10$). Disjoint $\mathcal{D}_1^{\text{v}}$ Temperature Scaling validation is shown alongside $\mathcal{D}_2^{\text{gate}}$.}
\label{tab:day2_ablations}
\footnotesize
\setlength{\tabcolsep}{3.5pt}
\resizebox{\textwidth}{!}{%
\begin{tabular}{@{}llcccccc@{}}
\toprule
Model & Arm & BAcc & ECE $\downarrow$ & RG Acc / Wr / Cond.\ Err & RG \% $\le 0.10$ & \textsc{RCPS} Acc / Wr / Cond.\ Err & \textsc{RCPS} \% $\le 0.10$ \\
\midrule
\textsc{UBM-Tiny} & \texttt{day2\_mean\_align\_frozen} (0 lbl) & 0.5306 & 0.0680 & 0.3052 / 0.0952 / 40.7\% & 64.7\% & 0.1919 / 0.0505 / 39.3\% & \textbf{94.1\%} \\
 & \texttt{day2\_self\_gate\_pf} (0 lbl) & 0.5330 & \textbf{0.0663} & 0.3097 / \textbf{0.0935} / 37.7\% & \textbf{64.7\%} & 0.2083 / \textbf{0.0551} / 35.7\% & \textbf{94.1\%} \\
 & \texttt{day2\_partial\_fit\_sup} & \textbf{0.5545} & 0.0849 & \textbf{0.3596} / 0.1047 / \textbf{36.6\%} & 55.9\% & \textbf{0.2510} / 0.0577 / \textbf{31.7\%} & 85.3\% \\
 & \texttt{LP (S1+S2, C=0.1 / CV+TScale)} & 0.5543 / 0.5145 & 0.1569 / 0.0590 & 0.3444 / 0.1057 vs.\ 0.3015 / 0.1032 & 58.8\% / 47.1\% & 0.2328 / 0.0614 vs.\ 0.2129 / 0.0654 & 85.3\% / 88.2\% \\
\midrule
\textsc{UBM-Base} & \texttt{day2\_mean\_align\_frozen} (0 lbl) & 0.5750 & 0.0716 & 0.3512 / \textbf{0.0908} / 33.2\% & 64.7\% & 0.2285 / \textbf{0.0497} / 30.0\% & 91.2\% \\
 & \texttt{day2\_self\_gate\_pf} (0 lbl) & 0.5700 & \textbf{0.0675} & 0.3490 / 0.0932 / 33.7\% & \textbf{67.6\%} & 0.2410 / 0.0524 / 31.7\% & 85.3\% \\
 & \texttt{day2\_partial\_fit\_sup} & \textbf{0.6072} & 0.0829 & \textbf{0.4457} / 0.1083 / 30.2\% & 58.8\% & \textbf{0.3318} / 0.0655 / 26.1\% & 79.4\% \\
 & \texttt{LP (S1+S2, C=0.1 / CV+TScale)} & 0.6041 / 0.5676 & 0.2049 / 0.0583 & 0.4033 / 0.0950 vs.\ 0.3737 / 0.0987 & 52.9\% / 58.8\% & 0.2869 / 0.0536 vs.\ 0.2693 / 0.0587 & \textbf{94.1\%} / 88.2\% \\
 & \texttt{LP (S1+S2, CV+TScale @ $\mathcal{D}_1^{\text{v}}$)} & 0.5676 & 0.0652 & 0.3727 / 0.0984 / 34.4\% & 58.8\% & 0.2692 / 0.0587 / 31.9\% & 91.2\% \\
\midrule
\textsc{REVE-Base} \texttt{pm} & \texttt{day2\_mean\_align\_frozen} (0 lbl) & 0.6452 & 0.1069 & 0.4482 / 0.1018 / 27.3\% & 55.9\% & 0.3203 / 0.0612 / 26.1\% & 88.2\% \\
 & \texttt{day2\_self\_gate\_pf} (0 lbl) & 0.6257 & 0.0939 & 0.4161 / \textbf{0.0932} / 26.9\% & 52.9\% & 0.3044 / 0.0594 / 25.3\% & 82.4\% \\
 & \texttt{day2\_mean\_align\_pf} & 0.6568 & 0.0991 & 0.4786 / 0.0990 / 24.9\% & \textbf{70.6\%} & \textbf{0.3741} / 0.0649 / 22.8\% & 82.4\% \\
 & \texttt{day2\_partial\_fit\_sup} & 0.6650 & 0.0969 & 0.4841 / 0.0955 / 24.6\% & 64.7\% & 0.3737 / 0.0612 / 21.7\% & 79.4\% \\
 & \texttt{LP (S1+S2, C=0.1 / CV+TScale)} & \textbf{0.6723} / 0.6567 & 0.1845 / \textbf{0.0714} & \textbf{0.5165} / 0.0986 vs.\ 0.5103 / 0.1016 & 61.8\% / 52.9\% & 0.3733 / 0.0517 vs.\ 0.3506 / \textbf{0.0466} & \textbf{94.1\%} / \textbf{94.1\%} \\
 & \texttt{LP (S1+S2, CV+TScale @ $\mathcal{D}_1^{\text{v}}$)} & 0.6567 & 0.0951 & 0.5078 / 0.1004 / 25.0\% & 52.9\% & 0.3484 / 0.0456 / \textbf{20.0\%} & \textbf{94.1\%} \\
\midrule
\textsc{REVE-Large} \texttt{pm} & \texttt{day2\_mean\_align\_pf} & 0.6547 & 0.0867 & 0.4641 / 0.0920 / 23.6\% & 64.7\% & 0.3243 / \textbf{0.0467} / 18.5\% & 91.2\% \\
 & \texttt{day2\_partial\_fit\_sup} & 0.6633 & 0.0931 & 0.4781 / 0.0925 / \textbf{22.6\%} & 58.8\% & 0.3353 / 0.0478 / \textbf{18.0\%} & 88.2\% \\
 & \texttt{LP (S1+S2, C=0.1 / CV+TScale)} & \textbf{0.6740} / 0.6722 & 0.1988 / \textbf{0.0650} & \textbf{0.4960} / 0.0939 vs.\ 0.4657 / \textbf{0.0830} & 52.9\% / 67.6\% & 0.3408 / 0.0446 vs.\ \textbf{0.3504} / 0.0479 & \textbf{94.1\%} / \textbf{94.1\%} \\
 & \texttt{LP (S1+S2, CV+TScale @ $\mathcal{D}_1^{\text{v}}$)} & 0.6722 & 0.0807 & 0.4689 / 0.0841 / 23.0\% & \textbf{70.6\%} & 0.3468 / 0.0463 / 18.5\% & \textbf{94.1\%} \\
\bottomrule
\end{tabular}}
\end{table}

\subsection{34-Subject Gradient \texttt{BaLoRA} vs.\ Frozen \texttt{QR-LDA\_cv} and Profile Size}
\label{sec:balora}

We evaluate Bayesian LoRA (\texttt{BaLoRA}) across \textbf{all $34$ subjects} at $@40$ on \textsc{REVE-Base}. Specifically, \texttt{BaLoRA} injects low-rank adapters ($\Delta W = \theta_B \theta_A$, rank $r_{\text{lora}}=4$, scaling $4.0$, all linear attention/MLP layers) where $\theta_B$ is point-estimated and only the rank-$4$ latent activation $z = x \theta_A^\top$ carries per-site local-reparameterization variance $\alpha \sum_i x_i^2 \theta_{A,r,i}^2$ ($\alpha = \operatorname{softplus}(\tilde{\alpha}) + 10^{-4}$), minimizing an evidence lower bound (ELBO) combining cross-entropy (CE) and KL regularization, $\mathrm{CE} + \beta\,\mathrm{KL}(\mathcal{N}(\theta_A, \alpha \theta_A^2)\,\|\,\mathcal{N}(0, r_{\text{prior}} \theta_A^2))$, with $\beta = 1.0$, $p_{\text{prior}} = 0.5$ ($r_{\text{prior}} = p_{\text{prior}}/(1-p_{\text{prior}}) = 1.0$), over 10 epochs ($\mathrm{lr}=3\times 10^{-4}$, batch size 16, weight decay $10^{-2}$, no per-subject tuning). We compare end-to-end \texttt{BaLoRA-Lin}, post-LoRA \texttt{QR-LDA\_cv} refit, and training-free frozen \texttt{QR-LDA\_cv}, separating cached head-fit latency ($23.1\text{ ms}$ mean across corpora) from one frozen 40-trial 22-ch encoder forward pass ($122.1\text{ ms}$ median on Apple Metal Performance Shaders (MPS); ${\sim}145\text{ ms}$ end-to-end vs.\ $10{,}284\text{ ms}$ for 10-epoch LoRA).

\begin{figure}[t]
\centering
\includegraphics[width=0.98\textwidth]{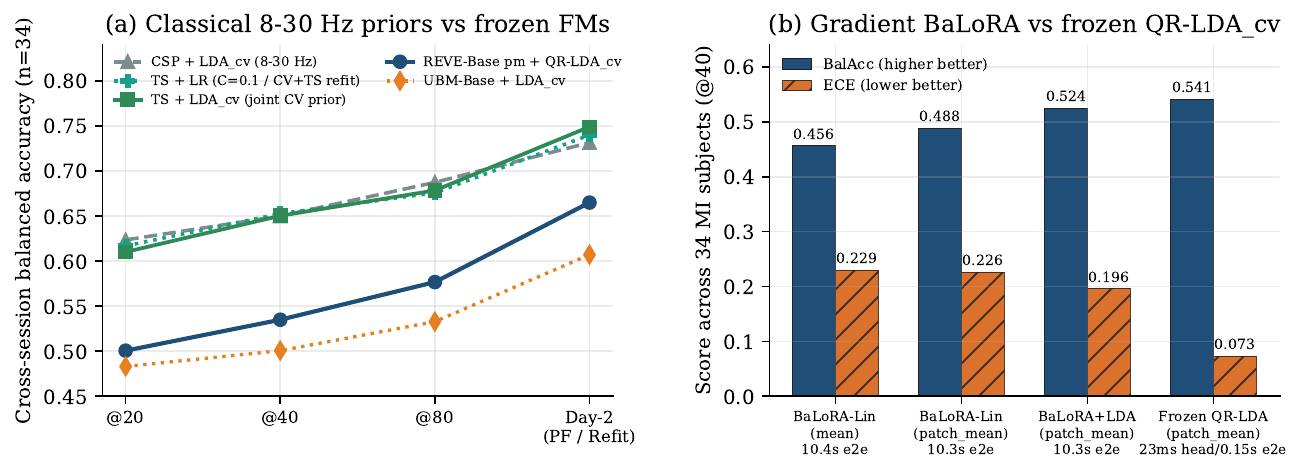}
\caption{(a) Complete $8\text{--}30\text{ Hz}$ classical vs.\ FM trajectory ($n=34$): \textsc{CSP+LDA\_cv} and \textsc{TS+LR (CV+TScale)} remain ahead across MI budgets, while \texttt{LDA\_cv} also improves \textsc{TS} calibration at $@40$. (b) Across all 34 MI subjects at $@40$, frozen \texttt{patch\_mean + QR-LDA\_cv} beats 10-epoch \texttt{BaLoRA} in accuracy, $3\times$ lower ECE, and ${\sim}70\times$ lower end-to-end runtime.}
\label{fig:classical_balora}
\end{figure}

Table~\ref{tab:balora} and Figure~\ref{fig:classical_balora}(b) show that: (i) switching \texttt{BaLoRA} from \texttt{mean} to \texttt{patch\_mean} improves $28/34$ subjects ($0.4560 \to 0.4876$, $p=2.29\times 10^{-4}$), yet (ii) on 40 shots without early-stopping/hyperparameter tuning, gradient fine-tuning overfits ($\mathrm{ECE} = 0.2261$ end-to-end; $0.1961$ post-LoRA LDA), so frozen \texttt{patch\_mean + QR-LDA\_cv} significantly beats \texttt{BaLoRA-Lin} ($0.5411$ vs.\ $0.4876$, $+5.34\text{ pp}$, $29/34$, $p=2.68\times 10^{-6}$) and \texttt{BaLoRA+LDA} ($0.5411$ vs.\ $0.5241$, $22/34$, $p=0.0027$) at $3\times$ lower ECE ($0.0733$) and ${\sim}70\times$ lower end-to-end runtime ($446\times$ on head fit).

\begin{table}[t]
\centering
\caption{34-subject 40-shot \texttt{BaLoRA} (rank $4$, 10 epochs on MPS) vs.\ frozen \texttt{QR-LDA\_cv} (head fit on CPU; frozen forward $122\text{ ms}$ on MPS) on \textsc{REVE-Base}.}
\label{tab:balora}
\footnotesize
\setlength{\tabcolsep}{4.5pt}
\resizebox{\textwidth}{!}{%
\begin{tabular}{@{}llccccc@{}}
\toprule
Pool & Method & BAcc $\uparrow$ & ECE $\downarrow$ & NLL $\downarrow$ & Head / E2E ms $\downarrow$ & BNCI14-001 / Zhou16 / BNCI15-001 / BNCI14-004 \\
\midrule
\texttt{mean} & \texttt{BaLoRA-Lin} & 0.4560 & 0.2290 & 1.2215 & 10{,}430 / 10{,}430 & 0.2971 / 0.4193 / 0.5500 / 0.5061 \\
 & \texttt{BaLoRA + QR-LDA\_cv} & 0.4598 & 0.4084 & 3.6846 & 10{,}443 / 10{,}443 & 0.2963 / 0.4140 / 0.5521 / 0.5206 \\
 & Frozen \texttt{QR-LDA\_cv} & \textbf{0.4675} & \textbf{0.0581} & \textbf{0.9172} & \textbf{13.0} / \textbf{135} & 0.3017 / 0.4164 / 0.5640 / 0.5273 \\
\midrule
\texttt{patch\_mean} & \texttt{BaLoRA-Lin} & 0.4876 & 0.2261 & 1.1425 & 10{,}284 / 10{,}284 & 0.3160 / 0.4713 / 0.5962 / 0.5217 \\
 & \texttt{BaLoRA + QR-LDA\_cv} & 0.5241 & 0.1961 & 1.4939 & 10{,}307 / 10{,}307 & 0.3777 / 0.5234 / 0.6246 / 0.5370 \\
 & Frozen \texttt{QR-LDA\_cv} & \textbf{0.5411} & \textbf{0.0733} & \textbf{0.8629} & \textbf{23.1} / \textbf{145} & \textbf{0.3781} / \textbf{0.5434} / \textbf{0.6385} / \textbf{0.5730} \\
\bottomrule
\end{tabular}}
\end{table}

\paragraph{Tuned standard LoRA and full fine-tuning (\textsc{BNCI2014-001}, $n=40$ vs.\ $n=288$).}
To address whether hyperparameter tuning, early stopping, post-hoc calibration, or a full Session-1 budget overturns the frozen result, Table~\ref{tab:tuned_lora_ft} evaluates textbook deterministic LoRA (\citealp{hu2022lora}; rank $4$, scaling $4.0$, $90$ linear sites, $724{,}664$ trainable parameters = $1.05\%$ of \textsc{REVE-Base}) and full fine-tuning (all $69{,}189{,}632$ parameters unfrozen) on \textsc{BNCI2014-001} ($n=9$, 4-class, \texttt{patch\_mean}, $d=11{,}264$) at both $n=40$ (matching Table~\ref{tab:balora}) and full Session~1 ($n=288$). All backprop arms optimize with AdamW ($\text{weight decay}=10^{-2}$, gradient-norm clip $1.0$) on a strict zero-leakage inner stratified $80/20$ split of Session~1 ($32/8$ at $n=40$; $232/56$ at $n=288$) for LR selection ($\{10^{-4}, 3\times 10^{-4}, 10^{-3}\}$ for LoRA, max $30$ epochs, patience $6$; $\{3\times 10^{-5}, 10^{-4}\}$ for full FT, max $20$ epochs, patience $5$), early stopping on inner val NLL, and $1$-parameter Temperature Scaling (\texttt{TScale}) on inner val logits. Reported wall-clock time includes the full LR grid search.

Two findings stand out. First, even with early stopping, LR tuning, and \texttt{TScale}, linear-head backprop loses decisively to frozen \texttt{QR-LDA\_cv} at \emph{both} budgets: tuned LoRA drops $-7.18\text{ pp}$ at $n=40$ ($0\text{W}/9\text{L}$, exact Wilcoxon $p=0.0039$) and $-8.45\text{ pp}$ at $n=288$ ($1\text{W}/8\text{L}$, $p=0.0195$), while full fine-tuning drops $-5.90\text{ pp}$ ($2\text{W}/7\text{L}$, $p=0.0391$) and $-11.19\text{ pp}$ ($0\text{W}/9\text{L}$, $p=0.0039$). Importantly, the $80/20$ inner split accounts for only a small fraction of this gap: evaluating frozen \texttt{QR-LDA\_cv} on the \emph{exact same $80\%$ training subset} yields $0.3661$ BAcc at $n=40$ ($-1.20\text{ pp}$ vs.\ $100\%$, still $+4.70\text{--}5.98\text{ pp}$ above backprop) and $0.5498$ at $n=288$ ($-1.66\text{ pp}$, still $+6.79\text{--}9.53\text{ pp}$ above backprop). At $n=40$, the noisy $8$-trial validation set ($2$ per class) likely explains why tuned LoRA ($0.3063$) dips slightly below untuned \texttt{BaLoRA-Lin} ($0.3160$ in Table~\ref{tab:balora}). \texttt{TScale} lowers backprop ECE sharply at $n=288$ ($0.0652\text{--}0.0680$ vs.\ $0.1272$ for frozen \texttt{QR-LDA\_cv}), yet leaves NLL and BAcc strictly worse ($1.1257\text{--}1.1766$ vs.\ $1.0774$). Second, the primary bottleneck is the \emph{classifier head}: refitting \texttt{QR-LDA\_cv} on all $n_{\text{cal}}$ embeddings from the exact same tuned LoRA encoder (we omit \texttt{Full FT + QR-LDA\_cv} to focus on the stronger adapted encoder) jumps accuracy by $+7.56\text{ pp}$ at $n=40$ ($0.3063 \to 0.3819$, tied with frozen $0.3781$, $p=0.8438$) and $+9.83\text{ pp}$ at $n=288$ ($0.4819 \to 0.5802$, $+1.39\text{ pp}$ vs.\ frozen, $6\text{W}/3\text{L}$, $p=0.2031$, best NLL $1.0435$)---at $155\times$ and $101\times$ higher end-to-end runtime.

\begin{table}[t]
\centering
\caption{Fair zero-leakage comparison of frozen \texttt{QR-LDA\_cv} ($80\%$ matched split and $100\%$ Session~1) vs.\ early-stopped, LR-tuned standard LoRA (rank $4$, $1.05\%$ params) and full fine-tuning ($69.2\text{M}$ params) on \textsc{BNCI2014-001} ($n=9$, \textsc{REVE-Base} \texttt{patch\_mean}, MPS). \texttt{TScale} denotes inner-val Temperature Scaling (distinct from Riemannian \textsc{TS}); \texttt{E2E} includes full LR search for backprop arms and one frozen forward pass for \texttt{QR-LDA\_cv}. Exact Wilcoxon $p$-values compare BAcc against $100\%$ frozen \texttt{QR-LDA\_cv}.}
\label{tab:tuned_lora_ft}
\footnotesize
\setlength{\tabcolsep}{6pt}
\renewcommand{\arraystretch}{0.92}
\resizebox{\textwidth}{!}{%
\begin{tabular}{@{}rlrrrrrl@{}}
\toprule
$n_{\text{cal}}$ & Method & BAcc $\uparrow$ & ECE $\downarrow$ & NLL $\downarrow$ & Fit (ms) & E2E (s) & $\Delta$ BAcc vs.\ Frozen ($p$) \\
\midrule
40 & Frozen \texttt{QR-LDA\_cv} ($80\%$ split) & 0.3661 & \textbf{0.0561} & 1.3376 & --- & --- & $-1.20\text{ pp}$ (matched split control) \\
 & Frozen \texttt{QR-LDA\_cv} ($100\%$) & 0.3781 & 0.0768 & \textbf{1.3233} & \textbf{38.1} & \textbf{0.18} & --- \\
 & Tuned LoRA (raw) & 0.3063 & 0.1803 & 1.5360 & --- & 27.9 & $-7.18\text{ pp}$ ($0\text{W}/9\text{L}$, $0.0039$) \\
 & Tuned LoRA + \texttt{TScale} & 0.3063 & 0.0914 & 1.4117 & --- & 27.9 & $-7.18\text{ pp}$ ($0\text{W}/9\text{L}$, $0.0039$) \\
 & Full FT (raw) & 0.3191 & 0.1456 & 1.4771 & --- & 13.8 & $-5.90\text{ pp}$ ($2\text{W}/7\text{L}$, $0.0391$) \\
 & Full FT + \texttt{TScale} & 0.3191 & 0.1147 & 1.4425 & --- & 13.8 & $-5.90\text{ pp}$ ($2\text{W}/7\text{L}$, $0.0391$) \\
 & Tuned LoRA + \texttt{QR-LDA\_cv} & \textbf{0.3819} & 0.1017 & 1.3901 & --- & 27.9 & $+0.39\text{ pp}$ ($4\text{W}/3\text{L}/2\text{T}$, $0.8438$) \\
\midrule
288 & Frozen \texttt{QR-LDA\_cv} ($80\%$ split) & 0.5498 & 0.1353 & 1.0971 & --- & --- & $-1.66\text{ pp}$ (matched split control) \\
 & Frozen \texttt{QR-LDA\_cv} ($100\%$) & 0.5664 & 0.1272 & 1.0774 & \textbf{422.0} & \textbf{1.55} & --- \\
 & Tuned LoRA (raw) & 0.4819 & 0.1292 & 1.2223 & --- & 155.9 & $-8.45\text{ pp}$ ($1\text{W}/8\text{L}$, $0.0195$) \\
 & Tuned LoRA + \texttt{TScale} & 0.4819 & \textbf{0.0652} & 1.1257 & --- & 155.9 & $-8.45\text{ pp}$ ($1\text{W}/8\text{L}$, $0.0195$) \\
 & Full FT (raw) & 0.4545 & 0.1067 & 1.2238 & --- & 70.1 & $-11.19\text{ pp}$ ($0\text{W}/9\text{L}$, $0.0039$) \\
 & Full FT + \texttt{TScale} & 0.4545 & 0.0680 & 1.1766 & --- & 70.1 & $-11.19\text{ pp}$ ($0\text{W}/9\text{L}$, $0.0039$) \\
 & Tuned LoRA + \texttt{QR-LDA\_cv} & \textbf{0.5802} & 0.0980 & \textbf{1.0435} & --- & 156.4 & $+1.39\text{ pp}$ ($6\text{W}/3\text{L}$, $0.2031$) \\
\bottomrule
\end{tabular}}
\end{table}

Table~\ref{tab:profiles} shows serialized user profile footprints across compression settings. Downcasting $Q$ to \texttt{float32} halves basis storage with zero observed accuracy drop ($\max |\Delta p| \le 10^{-5}$), and trimming or omitting raw replay buffers cuts a $26{,}752$-dimensional \textsc{REVE-Large} full-session profile from $123.1\text{ MB}$ to $41.1\text{ MB}$ ($-66.6\%$) and $32.8\text{ MB}$ ($-73.4\%$).

\begin{table}[t]
\centering
\caption{Serialized subspace profile size (KB) on full Session-1 calibration (Subject~1) across dimensions.}
\label{tab:profiles}
\footnotesize
\setlength{\tabcolsep}{4.5pt}
\resizebox{\textwidth}{!}{%
\begin{tabular}{@{}llrrrrrr@{}}
\toprule
Dataset & Backbone & $n_{\text{cal}}$ & $d$ & Dense/\texttt{f64} & Default (\texttt{f32} $Q$) & Capped Refs ($40$) & Inference-Only (No Refs) \\
\midrule
BNCI2014-004 & \textsc{UBM-Base} & 120 & 768 & 9{,}995 KB & 9{,}995 KB & 9{,}515 KB & 9{,}274 KB \\
Zhou2016 & \textsc{REVE-Base} \texttt{pm} & 179 & 7{,}168 & 20{,}930 KB & 15{,}918 KB & 8{,}133 KB & 5{,}893 KB \\
BNCI2014-001 & \textsc{REVE-Base} \texttt{pm} & 288 & 11{,}264 & 52{,}582 KB & 39{,}910 KB & 18{,}084 KB & 14{,}564 KB \\
BNCI2014-001 & \textsc{REVE-Large} \texttt{pm} & 288 & 26{,}752 & 123{,}059 KB & 92{,}963 KB & 41{,}130 KB & 32{,}769 KB \\
\bottomrule
\end{tabular}}
\end{table}

\subsection{Late Log-Prob Fusion, \textsc{BIOT}/\textsc{LaBraM}, and Bounded-Rank Compaction}
\label{sec:fusion_compaction}

\paragraph{Late log-probability fusion beats both \textsc{TS} and frozen FMs.}
Although classical $8\text{--}30\text{ Hz}$ Riemannian Tangent Space (\textsc{TS}) leads every frozen FM on Day-2 motor imagery ($0.7487$ vs.\ $0.6644$ for \textsc{REVE-Base} \texttt{patch\_mean} and $0.6074$ for \textsc{UBM-Base} across $34$ subjects), \emph{naive early concatenation} hurts badly: column-wise standardization erases per-block scaling and lets $768\text{--}11{,}264$ FM features drown out compact \textsc{TS} coordinates ($0.6834$, $-6.53\text{ pp}$ vs.\ \textsc{TS}, $p=2.40\times 10^{-4}$; block scaling $1/\sqrt{d_{\text{block}}}$ and pre-compression were not tested).

By contrast, posterior-level log-probability fusion,
\begin{equation}
  \log p(y\mid x) = w\,\log p_{\text{TS}}(y\mid x) + (1-w)\,\log p_{\text{FM}}(y\mid x) - \log Z,
\end{equation}
keeps each modality in its own calibrated Bayesian head and significantly outperforms both baselines (Table~\ref{tab:late_fusion}). A clear accuracy--calibration trade-off emerges: $50/50$ gives the highest BAcc ($0.7666$, $p=0.0078$) at higher ECE ($0.1044$ vs.\ $0.0805$), whereas $70/30$ achieves the lowest NLL ($0.5377$, $0.7626$ BAcc, $p=0.0026$). Selecting $w_{\text{TS}}$ by minimizing NLL on $\mathcal{D}_2^{\text{gate}}$ ($\bar{w}_{\text{TS}}=0.79$ for \textsc{REVE-Base} \texttt{pm}) improves \emph{every} metric over \textsc{TS}: BAcc ($0.7487 \to 0.7572$, $p=0.0229$, $12\text{W}/4\text{L}/18\text{T}$ with $w_{\text{TS}}=1.0$ on $10/34$ subjects), ECE ($0.0805 \to 0.0787$), NLL ($0.5598 \to 0.5383$), marginal \texttt{RiskGate} acceptance ($69.2\% \to 72.0\%$), and \textsc{RCPS-UCB} acceptance ($58.1\% \to 60.4\%$).

\begin{table}[t]
\centering
\caption{Day-2 \texttt{partial\_fit} fusion ($34$ MI subjects, $4$ MOABB corpora) and pretrained \textsc{BIOT}/\textsc{LaBraM} checkpoints (\textsc{BNCI2014-001}, $9$ subjects). All heads use \texttt{LDA\_cv} with forgetting $\lambda=0.9$. Shorthand: \emph{unip.} = unipolar, \emph{bip.} = bipolar, \emph{cal.} = simplex-NLL calibrated weight on $\mathcal{D}_2^{\text{gate}}$. Note: paired trial alignment accounts for the small offset vs.\ Table~\ref{tab:classical_mi} (\textsc{TS} $0.7487$ vs.\ $0.7491$; \textsc{RCPS} acceptance $58.1\%$ vs.\ $57.43\%$). For the $34$-subject calibrated rows, the gate threshold reused $\mathcal{D}_2^{\text{gate}}$; strict finite-sample coverage requires a disjoint split (shown below for bipolar \textsc{BIOT}).}
\label{tab:late_fusion}
\footnotesize
\setlength{\tabcolsep}{4.5pt}
\renewcommand{\arraystretch}{0.94}
\resizebox{\textwidth}{!}{%
\begin{tabular}{@{}lrrrr@{}}
\toprule
Pipeline & BAcc & ECE & NLL & $\Delta$ vs.\ \textsc{TS} (Wilcoxon $p$) \\
\midrule
\multicolumn{5}{@{}l}{\textit{34 MI subjects (4 MOABB corpora, Day-2 \texttt{partial\_fit})}} \\
\textsc{TS} ($8\text{--}30\text{ Hz}$, OAS) & 0.7487 & 0.0805 & 0.5598 & --- \\
\textsc{UBM-Base} alone & 0.6074 & 0.0830 & 0.7823 & $-14.13\text{ pp}$ ($3/34$, $8.12\times 10^{-7}$) \\
\textsc{REVE-Base} \texttt{pm} alone & 0.6644 & 0.0964 & 0.7372 & $-8.43\text{ pp}$ ($5/34$, $6.80\times 10^{-5}$) \\
Naive early concat \textsc{TS}+\textsc{REVE-Base} \texttt{pm} & 0.6834 & 0.0943 & 0.7073 & $-6.53\text{ pp}$ ($5/34$, $2.40\times 10^{-4}$) \\
Late $\log p$ (\textsc{TS}+\textsc{UBM-Base}, 70/30) & 0.7582 & 0.0873 & 0.5490 & $+0.95\text{ pp}$ ($20/34$, $0.0252$) \\
Late $\log p$ (\textsc{TS}+\textsc{UBM-Base}, cal.\ $\bar{w}_{\text{TS}}{=}0.86$) & 0.7562 & \textbf{0.0760} & 0.5464 & $+0.75\text{ pp}$ ($11\text{W}/5\text{L}/18\text{T}$, $0.0591$) \\
Late $\log p$ (\textsc{TS}+\textsc{REVE-Base} \texttt{pm}, 80/20) & 0.7600 & 0.0873 & 0.5397 & $+1.14\text{ pp}$ ($20/34$, $0.0013$) \\
Late $\log p$ (\textsc{TS}+\textsc{REVE-Base} \texttt{pm}, 70/30) & 0.7626 & 0.0914 & \textbf{0.5377} & $+1.39\text{ pp}$ ($21/34$, $0.0026$) \\
Late $\log p$ (\textsc{TS}+\textsc{REVE-Base} \texttt{pm}, 50/50) & \textbf{0.7666} & 0.1044 & 0.5522 & $+1.79\text{ pp}$ ($20/34$, $0.0078$) \\
Late $\log p$ (\textsc{TS}+\textsc{REVE-Base} \texttt{pm}, cal.\ $\bar{w}_{\text{TS}}{=}0.79$) & 0.7572 & 0.0787 & 0.5383 & $+0.85\text{ pp}$ ($12\text{W}/4\text{L}/18\text{T}$, $0.0229$) \\
\midrule
\multicolumn{5}{@{}l}{\textit{\textsc{BNCI2014-001} (9 subjects, 4-class, real pretrained \texttt{braindecode} checkpoints)}} \\
\textsc{TS} (22 ch, dynamic / static ref.) & 0.6749 & 0.0847 / 0.0898 & 0.7928 / 0.7727 & --- \\
\textsc{BIOT} (18 ch unip., $0.5\text{--}45\text{ Hz}$, $d=256$) & 0.3441 & 0.0567 & 1.3178 & $-33.08\text{ pp}$ ($0/9$, $0.0039$) \\
\textsc{BIOT} (18 ch bip., $0.5\text{--}45\text{ Hz}$, 95th-pct) & 0.4463 & --- & 1.1887 & $-22.86\text{ pp}$ ($+10.22$ vs.\ unip.\ 0.3441) \\
\textsc{BIOT} (18 ch bip., $8\text{--}30\text{ Hz}$, 95th-pct) & 0.4918 & 0.0752 & 1.1137 & $-18.31\text{ pp}$ ($+15.47$ vs.\ unip.\ 0.3371) \\
Late $\log p$ (\textsc{TS}+\textsc{BIOT} bip., 80/20, static TS) & 0.6894 & 0.0985 & 0.7671 & $+1.45\text{ pp}$ ($7\text{W}/1\text{L}/1\text{T}$, $0.0273$) \\
Late $\log p$ (\textsc{TS}+\textsc{BIOT} bip., 70/30, static TS) & \textbf{0.6913} & 0.1083 & 0.7730 & $+1.64\text{ pp}$ ($5\text{W}/2\text{L}/2\text{T}$, $0.1094$) \\
Late $\log p$ (\textsc{TS}+\textsc{BIOT} bip., disjoint cal.\ $\bar{w}_{\text{TS}}{=}0.95$) & 0.6799 & \textbf{0.0838} & \textbf{0.7606} & $+0.51\text{ pp}$ ($2\text{W}/0\text{L}/7\text{T}$, $0.50$) \\
Late $\log p$ (\textsc{TS}+\textsc{BIOT} unip., 70/30) & 0.6793 & 0.0996 & 0.8031 & $+0.44\text{ pp}$ ($6/9$, $0.0938$) \\
Late $\log p$ (\textsc{TS}+\textsc{BIOT} unip., cal.\ $\bar{w}_{\text{TS}}{=}0.94$) & 0.6749 & 0.0869 & 0.7913 & $+0.00\text{ pp}$ ($1/9$, $1.00$) \\
\textsc{LaBraM} CLS (22 ch, $d=200$) & 0.3119 & 0.0353 & 1.3637 & $-36.30\text{ pp}$ ($0/9$, $0.0039$) \\
\textsc{LaBraM} \texttt{patch\_mean} (22 ch, $d=4{,}400$) & 0.3504 & 0.0681 & 1.3125 & $-32.45\text{ pp}$ ($0/9$, $0.0039$) \\
Late $\log p$ (\textsc{TS}+\textsc{LaBraM} \texttt{pm}, cal.\ $\bar{w}_{\text{TS}}{=}0.93$) & 0.6730 & 0.0880 & 0.7928 & $-0.19\text{ pp}$ ($0/9$, $0.50$) \\
\bottomrule
\end{tabular}}
\end{table}

\paragraph{Generalizing to \textsc{BIOT} and \textsc{LaBraM}.}
Table~\ref{tab:late_fusion} also evaluates real pretrained checkpoints loaded via \texttt{braindecode}: \texttt{biot-pretrained-six-datasets-18chs} (18 channels) and \texttt{labram-pretrained} (all $22/22$ matched channels).

\emph{\textsc{BIOT}: montage and band matching matter.} Because \textsc{BIOT} was pretrained on bipolar clinical montages (\textsc{SHHS}, \textsc{PREST}, \textsc{CHB-MIT}, \textsc{IIIC}, \textsc{TUAB}, \textsc{TUEV}), passing the first $18$ unipolar \textsc{BNCI2014-001} channels severely understates it ($0.3441$ BAcc at $0.5\text{--}45\text{ Hz}$). Switching to $18$ local motor-strip bipolar pairs immediately recovers $+8.96\text{ pp}$ with z-score ($0.4337$, NLL $1.1875$), $+9.34\text{ pp}$ with robust scaling ($0.4375$, NLL $1.1774$), and $+10.22\text{ pp}$ with 95th-percentile amplitude scaling ($0.4463$, exceeding Day-2 \textsc{REVE-Base} \texttt{mean} at $0.4167$ on \textsc{BNCI2014-001}). Switching the bipolar input itself to the $8\text{--}30\text{ Hz}$ motor-imagery band lifts standalone \textsc{BIOT} from $0.3371$ (unipolar $8\text{--}30\text{ Hz}$) to $0.4918$ BAcc ($+15.47\text{ pp}$, NLL $1.3141 \to 1.1137$). For late $\log p$ fusion, we pair this checkpoint with a \emph{static} \textsc{TS} reference (freezing online Riemannian covariance updates during calibration; BAcc $0.6749$, ECE $0.0898$, NLL $0.7727$, \textsc{RCPS} $0.3712$ accepted / $0.0562$ wrong). Fusion reaches $0.6894$ at $80/20$ ($+1.45\text{ pp}$, $7\text{W}/1\text{L}/1\text{T}$, exact Wilcoxon $p=0.0273$; unadjusted for multiple comparisons at $n=9$) and $0.6913$ at $70/30$ ($p=0.1094$). Strictly disjoint weight and gate calibration yields $0.6799$ ($2\text{W}/0\text{L}/7\text{T}$), improving over the static \textsc{TS} reference in ECE ($0.0898 \to 0.0838$), NLL ($0.7727 \to 0.7606$), and wrong-and-accepted commands ($0.056 \to 0.049$ at $0.358$ vs.\ $0.371$ accepted). By contrast, unipolar $8\text{--}30\text{ Hz}$ \textsc{BIOT} assigns $w_{\text{TS}}=1.000$ on $9/9$ subjects.

\emph{\textsc{LaBraM}: \texttt{patch\_mean} transfers even without zero-padding.} On $4\text{ s}$ MI epochs, \textsc{LaBraM}'s $15\text{ s}$ positional buffer forces ${\sim}73\%$ zero-padding, so part of \texttt{patch\_mean}'s $+3.85\text{ pp}$ advantage over the CLS token ($0.3504$ vs.\ $0.3119$) may stem from excluding empty tokens. To verify whether the effect persists without padding, we also test the first $5$ paired overnight Sleep-EDF recordings (seed-0 order; $30\text{ s}$ bipolar \texttt{Fpz-Cz}/\texttt{Pz-Oz} split into two \emph{unpadded} $15\text{ s}$ windows; \textsc{BIOT} requires $18$ fixed channels and cannot run natively on $2$-ch polysomnography, PSG). Mapped to nearest unipolar proxies \texttt{FPZ}/\texttt{PZ}, \textsc{LaBraM} improves from $\kappa = 0.6179 \to 0.6520$ (CLS, Night-2 \texttt{partial\_fit}) to $\kappa = 0.6494 \to 0.6813$ (\texttt{patch\_mean}, $d=400$), winning $5/5$ pairs over CLS ($+0.0315$ Day-1, $+0.0293$ Night-2; exact two-sided Wilcoxon floor at $n=5$ is $p=0.0625$) while trailing \textsc{UBM-Base} on the same $5$ pairs ($0.7023 \to 0.7579$). Across all weaker checkpoints, NLL weight calibration automatically sets $\bar{w}_{\text{TS}} \in [0.93, 1.00]$, protecting against negative transfer.

\emph{\textsc{NeuroRVQ}: compact $6.29\text{M}$ multi-scale FM ($34$ MI subjects).} We evaluate the pretrained \textsc{NeuroRVQ} checkpoint ($23.5\text{ MB}$ safetensors, $11\times$ smaller than \textsc{REVE-Base}) at $0.5\text{--}45\text{ Hz}$ across all $34$ MI subjects ($d \in [9{,}600, 70{,}400]$, \texttt{max\_subspace\_rank=64}, mean QR-basis RAM $20.08\text{ MB}$) under strictly disjoint Day-2 splits ($30\%$ \texttt{partial\_fit}, $17.5\%$ weight calibration, $17.5\%$ \textsc{RCPS-UCB} gate at $\alpha=\delta=0.10$, $35\%$ test). Standalone \textsc{NeuroRVQ} trails static $8\text{--}30\text{ Hz}$ \textsc{TS} ($0.5939$ vs.\ $0.7462$, $p=2.8\times 10^{-6}$). Yet late $\log p$ fusion at $70/30$ lifts BAcc to $0.7593$ ($+1.30\text{ pp}$, $19\text{W}/2\text{L}/13\text{T}$, $p=0.0046$, accept $42.9\% \to 46.6\%$), and strictly disjoint calibrated fusion ($\bar{w}_{\text{TS}}=0.774$) improves every metric simultaneously: BAcc $0.7551$ ($+0.88\text{ pp}$, $14\text{W}/2\text{L}/18\text{T}$, $p=0.0130$), ECE $0.0986 \to 0.0940$, NLL $0.5549 \to 0.5414$, accept $44.4\%$, and wrong $4.2\%$. On \textsc{BNCI2014-001} ($n=9$, $d=70{,}400$), $50/50$ fusion reaches $0.7467$ vs.\ $0.7000$ ($+4.67\text{ pp}$, $8\text{W}/0\text{L}/1\text{T}$, $p=0.0078$), and disjoint calibration hits $0.7167$ ($6\text{W}/0\text{L}/3\text{T}$, $p=0.0312$).

\emph{Triple fusion (\textsc{TS}+\textsc{NeuroRVQ}+\textsc{CBraMod}) and scaled PoE.} Pairing static $8\text{--}30\text{ Hz}$ \textsc{TS} with \textsc{NeuroRVQ} ($6.29\text{M}$) and \textsc{CBraMod} ($4.99\text{M}$) across all $34$ MI subjects (disjoint Day-2 splits, \textsc{RCPS-UCB} $\alpha=\delta=0.10$) yields our strongest MI result. Simplex-constrained fusion raises BAcc to $0.7581$ ($+1.18\text{ pp}$, $13\text{W}/3\text{L}/18\text{T}$, $p=0.0086$), while temperature-scaled equal $33/33/33$ fusion cuts ECE ($0.1698 \to 0.0805$) and NLL ($0.6022 \to 0.5041$). Unconstrained non-negative scaled Product-of-Experts ($\bar{\mathbf{a}}=[1.021, 0.942, 0.598]$) wins on \emph{all four corpora}: BAcc $0.7462 \to 0.7727$ ($+2.65\text{ pp}$, $20\text{W}/6\text{L}/8\text{T}$, $p=0.00095$), ECE $0.0986 \to 0.0859$, NLL $0.5549 \to 0.5009$, and acceptance $42.9\% \to 50.8\%$ at $4.5\%$ wrong.

On \textsc{BNCI2014-001} ($n=9$), adding a second classical expert (\textsc{TS}+\textsc{CSP}, $-0.33\text{ pp}$, $p\ge 0.94$) or a broadband \textsc{TS} dual-band PoE ($0.7233$, $p=0.1523$) does not significantly beat static \textsc{TS}. By contrast, \textsc{TS}+\textsc{NeuroRVQ}+\textsc{CBraMod} ($33/33/33+T$) reaches $0.7589$ ($9\text{W}/0\text{L}/0\text{T}$, $p=0.0039$, ECE $0.0739$, NLL $0.6274$, $62.0\%$ accepted / $6.8\%$ wrong).

\emph{Test-time perturbations and channel removal (\textsc{BNCI2014-001}, $n=9$).} Under $+10\text{ dB}$ additive white noise, \textsc{TS} collapses to $0.2678$ while \textsc{NeuroRVQ} holds $0.5067$ ($-3.4\text{ pp}$); an unguarded \textsc{RCPS-UCB} gate accepts $34.6\%$ wrong commands. Our robust \texttt{median/MAD} \texttt{OODGuard} ($z=4.0$, calibrated on the target session) preserves clean accuracy ($0.7311$), recovers $+20.67\text{ pp}$ at $+10\text{ dB}$ white noise ($0.2944 \to 0.5011$, wrong $34.6\% \to 1.6\%$), and cuts wrong commands from $17.1\text{--}40.6\%$ to $0.0\text{--}1.3\%$ under $1/f$ pink noise ($+10$ to $-3\text{ dB}$) and region dropout. Physically removing dropped channels instead of zero-padding lifts \textsc{NeuroRVQ} by $+6.25\text{ pp}$ ($p=0.1$), $+5.79\text{ pp}$ ($p=0.3$), and $+4.71\text{ pp}$ ($p=0.5$). Reproducibility CSVs for this subsection are archived in \texttt{paper/foundation\_adaptation/\allowbreak results/} under the prefixes \texttt{bench\_neurorvq\_*}, \texttt{bench\_triple\_\allowbreak fusion\_*}, \texttt{bench\_rcps\_noise\_\allowbreak stress\_*}, \texttt{bench\_pink\_region\_\allowbreak stress\_*}, \texttt{bench\_dropout\_zeropad\_\allowbreak vs\_remove\_*}, \texttt{bench\_head\_bakeoff\_\allowbreak 34subj}, and \texttt{bench\_ood\_z\_\allowbreak sweep\_*}.

\begin{table}[t]
\centering
\caption{Per-corpus Day-2 breakdown of \textsc{TS} ($8\text{--}30\text{ Hz}$, static) vs.\ triple scaled PoE fusion (\textsc{TS}+\textsc{NeuroRVQ}+\textsc{CBraMod}) with 10{,}000-resample bootstrap $95\%$ CIs and exact paired Wilcoxon $p$-values (CSV: \texttt{bench\_triple\_fusion\_per\_corpus\_ci.csv}). Reporting per-corpus rows avoids mixing chance floors across 2-, 3-, and 4-class tasks.}
\label{tab:triple_per_corpus}
\footnotesize
\setlength{\tabcolsep}{4pt}
\resizebox{\textwidth}{!}{%
\begin{tabular}{@{}lrrrrrrr@{}}
\toprule
Corpus ($n$, $K$) & \textsc{TS} BAcc [95\% CI] & Triple PoE BAcc [95\% CI] & $\Delta$ [95\% CI] & W/L/T ($p$) & ECE (\textsc{TS}$\to$PoE) & NLL (\textsc{TS}$\to$PoE) & Accept / Wrong \\
\midrule
\textsc{BNCI2014-001} ($9$, $4$) & 0.7000 [0.624, 0.771] & \textbf{0.7489} [0.686, 0.810] & $+4.89$ pp [$+2.67$, $+7.22$] & 7/0/2 ($0.0078$) & $0.119 \to 0.087$ & $0.686 \to 0.562$ & $55.6\% / 5.7\%$ \\
\textsc{BNCI2014-004} ($9$, $2$) & 0.6671 [0.608, 0.730] & \textbf{0.6786} [0.612, 0.746] & $+1.15$ pp [$-0.79$, $+2.88$] & 5/1/3 ($0.2812$) & $0.107 \to 0.088$ & $0.623 \to 0.607$ & $28.1\% / 3.9\%$ \\
\textsc{BNCI2015-001} ($12$, $2$) & 0.8405 [0.767, 0.910] & \textbf{0.8607} [0.805, 0.914] & $+2.02$ pp [$+0.00$, $+4.29$] & 5/4/3 ($0.1836$) & $0.072 \to 0.085$ & $0.371 \to 0.340$ & $66.3\% / 3.8\%$ \\
\textsc{Zhou2016} ($4$, $3$) & 0.7455 [0.668, 0.828] & \textbf{0.7740} [0.757, 0.794] & $+2.84$ pp [$-3.43$, $+8.89$] & 3/1/0 ($0.6250$) & $0.114 \to 0.081$ & $0.660 \to 0.609$ & $44.8\% / 5.5\%$ \\
\midrule
Pooled ($34$, mixed) & 0.7462 [0.702, 0.791] & \textbf{0.7727} [0.734, 0.811] & $+2.65$ pp [$+1.28$, $+4.04$] & 20/6/8 ($0.00095$) & $0.099 \to 0.086$ & $0.555 \to 0.501$ & $50.8\% / 4.5\%$ \\
\bottomrule
\end{tabular}}
\end{table}

\begin{table}[t]
\centering
\caption{34-subject Day-1 $\to$ Day-2 head bake-off on frozen \textsc{NeuroRVQ} and \textsc{CBraMod} \texttt{patch\_mean} embeddings (4 MI corpora, standardized; CSV: \texttt{bench\_head\_bakeoff\_34subj.csv}). \texttt{LogReg\_CV\_TempScale} uses 3-fold inner CV over $C \in [10^{-4}, 1]$ plus OOF scalar temperature scaling.}
\label{tab:head_bakeoff_34}
\footnotesize
\setlength{\tabcolsep}{5pt}
\begin{tabular}{@{}llrrrr@{}}
\toprule
Backbone & Head & BAcc $\uparrow$ & ECE $\downarrow$ & NLL $\downarrow$ & Fit (ms) $\downarrow$ \\
\midrule
\textsc{NeuroRVQ} & \texttt{LogReg (C=1)} & 0.5670 & 0.3172 & 1.7586 & 173.3 \\
\textsc{NeuroRVQ} & \texttt{LogReg (CV)+TempScale} & 0.5590 & \textbf{0.0592} & \textbf{0.8237} & 6{,}927.8 \\
\textsc{NeuroRVQ} & \texttt{NimbusLDA (lda\_cv, cap=64)} & \textbf{0.5780} & 0.0910 & 0.8315 & 789.8 \\
\textsc{NeuroRVQ} & \texttt{NimbusProbit} & 0.5730 & 0.1036 & 0.8381 & \textbf{227.1} \\
\midrule
\textsc{CBraMod} & \texttt{LogReg (C=1)} & 0.5566 & 0.3267 & 1.9006 & \textbf{26.5} \\
\textsc{CBraMod} & \texttt{LogReg (CV)+TempScale} & 0.5469 & \textbf{0.0670} & \textbf{0.8507} & 348.7 \\
\textsc{CBraMod} & \texttt{NimbusLDA (lda\_cv, cap=64)} & 0.5457 & 0.0695 & 0.8564 & 123.3 \\
\textsc{CBraMod} & \texttt{NimbusProbit} & \textbf{0.5607} & 0.1272 & 0.9165 & 277.2 \\
\bottomrule
\end{tabular}
\end{table}

\paragraph{Per-corpus CIs, 34-subject head bake-off, and \texttt{OODGuard} threshold sensitivity.}
Table~\ref{tab:triple_per_corpus} breaks down the $34$-subject triple PoE gain per corpus so readers do not rely on a single mixed-chance average: \textsc{TS}+\textsc{NeuroRVQ}+\textsc{CBraMod} improves BAcc on all $4/4$ corpora, with the largest gain on $4$-class \textsc{BNCI2014-001} ($+4.89\text{ pp}$, $95\%$ CI $[+2.67, +7.22]$, $7\text{W}/0\text{L}/2\text{T}$, $p=0.0078$). Table~\ref{tab:head_bakeoff_34} extends our head comparison from $n=9$ to all $34$ MI subjects on frozen \textsc{NeuroRVQ} and \textsc{CBraMod}: untuned \texttt{LogReg(C=1)} suffers severe miscalibration ($\mathrm{ECE}=0.3172\text{--}0.3267$, $\mathrm{NLL}=1.76\text{--}1.90$); inner-CV plus temperature scaling closes calibration but is $2.8\text{--}8.8\times$ slower than \texttt{NimbusLDA} and $30.5\times$ slower than \texttt{NimbusProbit} on \textsc{NeuroRVQ}. On \textsc{NeuroRVQ}, \texttt{NimbusLDA} beats \texttt{LogReg(CV)+TempScale} by $+1.90\text{ pp}$ BAcc ($28\text{W}/5\text{L}$, $p=0.00030$) and cuts ECE vs.\ \texttt{LogReg(C=1)} by $-0.2262$ ($33\text{W}/1\text{L}$, $p=2.33\times 10^{-10}$); on \textsc{CBraMod}, \texttt{NimbusLDA} matches \texttt{LogReg(CV)+TempScale} calibration ($\mathrm{ECE}=0.0695$ vs.\ $0.0670$, $\mathrm{NLL}=0.8564$ vs.\ $0.8507$) while \texttt{NimbusProbit} leads BAcc ($0.5607$, $+1.37\text{ pp}$ vs.\ \texttt{LogReg(CV)+TempScale}, $p=0.0255$). Finally, sweeping \texttt{OODGuard} $z_{\text{threshold}} \in [2.0, 8.0]$ on \textsc{BNCI2014-001} ($n=9$, CSV: \texttt{bench\_ood\_z\_sweep\_bnci2014\_001.csv}) reveals a practical nuance: when the guard is fitted on Session~1 \emph{only} (no target-session recalibration), natural cross-session RMS shift causes $z=4.0$ to flag $21.8\%$ of clean Day-2 \textsc{TS} trials ($0.6814 \to 0.6644$ BAcc). Raising the threshold to $z=6.0$ drops clean false flags to $5.9\%$ ($0.6795$ BAcc, $55.0\%$ vs.\ $55.2\%$ acceptance) while still catching $100\%$ of white $+10/0\text{ dB}$, pink $+10/0\text{ dB}$, and region-dropout trials (white $+10\text{ dB}$: $0.3375 \to 0.4920$, wrong $39.3\% \to 3.1\%$; white/pink $0\text{ dB}$ and motor-dropout wrong $\to 0.0\%$).

\paragraph{Fisher-first bounded-rank compaction for lifelong streaming.}
In exact subspace mode, $Q$ grows by up to $n_{\text{new}}$ rows per batch. To bound memory and latency over arbitrarily long streams, we cap the basis at rank $r_{\max}$ by projecting an expanded basis ($r_{\text{cur}} > r_{\max}$) through a \emph{Fisher-discriminant-first} orthonormal matrix $U = [U_1, U_2] \in \mathbb{R}^{r_{\text{cur}} \times r_{\max}}$. Let $B \in \mathbb{R}^{r_{\text{cur}} \times K}$ have columns $\sqrt{w_k}\,(\mu_k - \bar{\mu})$ with $w_k = \kappa_k / \sum_j \kappa_j$ and $\Psi = L_\Psi L_\Psi^\top$. Taking the thin SVD of the whitened class means $L_\Psi^{-1} B = U_w \Sigma_w V_w^\top$ and back-projecting yields at most $K-1$ canonical Mahalanobis discriminant directions, which are QR-orthonormalized to form $U_1$; the remaining $r_{\max} - k_{\text{disc}}$ columns $U_2$ are the top eigenvectors of the orthogonal excess scatter $P_\perp (\Psi - I) P_\perp$, where $P_\perp = I - U_1 U_1^\top$:
\begin{equation}
  U_1 = \operatorname{qr}\!\big(L_\Psi^{-\top} U_w\big), \qquad
  Q \leftarrow U^\top Q, \quad
  \mu_{k,\parallel} \leftarrow U^\top \mu_k, \quad
  \Psi_\parallel \leftarrow U^\top \Psi U.
\end{equation}
If orthonormality drift of $Q$ exceeds $10^{-11}$, we re-orthonormalize via the symmetric factor $G^{-1/2}$ where $G = QQ^\top$. Discarded complement directions reset to $I_{d - r_{\max}}$ with active-block degrees of freedom $\nu_{\text{eff}} = \nu_{\text{orig}} - (d - r_{\max})$, preserving $\mathrm{df} = \nu_{\text{eff}} - r_{\max} + 1 = \nu_{\text{orig}} - d + 1$.

Table~\ref{tab:compaction} evaluates streaming \textsc{BNCI2014-001} ($n=9$, \textsc{REVE-Base} \texttt{patch\_mean}, $d=11{,}264$, $48$ initial + $16\times 24$ streaming trials, scored on the final $144$ trials of Session~2). Whereas naive scatter-priority compaction collapses at $r_{\max}=64$ ($0.4977$ BAcc, $0.2441$ ECE), Fisher-first compaction shrinks basis memory $6.7\times$ ($37.12 \to 5.50\text{ MB}$), speeds up the final update $1.5\times$ ($21.95 \to 14.45\text{ ms}$), and stays within $1.31\text{ pp}$ of the exact rank-$432$ state ($p=0.1914$). At $r_{\max}=256$, per-batch SVD overhead makes updates slower than the uncapped state ($35.88$ vs.\ $21.95\text{ ms}$); latency gains appear once $r_{\max} \le 128$ ($19.97$ and $14.45\text{ ms}$). Notably, ECE and NLL improve monotonically with tighter compression ($432 \to 256 \to 128 \to 64$), because reverting noisy high-variance tail directions to isotropic $I$ acts as implicit regularization that curbs overconfidence across repeated streaming updates.

\begin{table}[t]
\centering
\caption{Fisher-first bounded-rank compaction vs.\ exact streaming state and naive scatter-priority truncation (\textsc{BNCI2014-001}, $n=9$, \textsc{REVE-Base} \texttt{patch\_mean}, $d=11{,}264$). Exact Wilcoxon $p$-values and win counts are vs.\ exact rank $432$.}
\label{tab:compaction}
\footnotesize
\setlength{\tabcolsep}{5pt}
\resizebox{\textwidth}{!}{%
\begin{tabular}{@{}lrrrrrr@{}}
\toprule
Strategy / Cap & $Q$ (MB) & Final Update (ms) & BAcc $\uparrow$ & ECE $\downarrow$ & NLL $\downarrow$ & vs.\ Exact ($p$) \\
\midrule
Exact (no cap, $r=432$) & 37.12 & 21.95 & \textbf{0.6227} & 0.1748 & 1.1377 & --- \\
Fisher-first ($r_{\max}=256$) & 22.00 & 35.88 & \textbf{0.6227} & 0.1453 & 1.0492 & BAcc $3\text{W}/2\text{T}$ ($1.00$); ECE $8/9$ ($0.0117$) \\
Fisher-first ($r_{\max}=128$) & 11.00 & 19.97 & 0.6026 & 0.1299 & 0.9859 & BAcc $3/9$ ($0.1758$); ECE $6/9$ ($0.0742$) \\
Fisher-first ($r_{\max}=64$) & \textbf{5.50} & \textbf{14.45} & 0.6096 & \textbf{0.1099} & \textbf{0.9737} & BAcc $4/9$ ($0.1914$); ECE $7/9$ ($0.0547$) \\
Naive scatter-first ($r_{\max}=64$) & \textbf{5.50} & --- & 0.4977 & 0.2441 & --- & $-12.50\text{ pp}$ BAcc collapse \\
\bottomrule
\end{tabular}}
\end{table}

\section{Limitations and Practical Deployment Guidance}

\begin{itemize}[leftmargin=1.5em,itemsep=0pt,topsep=1pt]
  \item \textbf{Isotropic prior, exactness scope, \& double-descent at $n \approx d$:} Exact QR-subspace reduction holds strictly under $\mu_0 = 0, \Psi_0 = I_d$; it does not generalize to arbitrary non-isotropic covariance priors, and the capped-rank streaming variant ($r_{\max}=64$) is a bounded-memory approximation rather than lossless. On dense representations near $n \approx d$ (previously observed on $@80$ 13--14ch \textsc{TS+LDA\_cv} and $d=768$ Sleep-EDF), unscaled $\Psi_0 = I_d$ exhibits double-descent instability, which is cured in \texttt{nimbus-bci} via joint $(\kappa_0, \psi_{\text{scale}})$ cross-validation when $n < 4d, d < 1024$ (lifting \textsc{TS+LDA\_cv} to $0.6785$ at $@80$ and $0.7491$ on Day-2, and \textsc{UBM-Base} Sleep-EDF to $0.7658$). On very high-dimensional, imbalanced embeddings where the backbone emits pre-flattened features ($d=48{,}000$, $n=841$ on Sleep-EDF pair~0 with \texttt{braindecode/neurorvq-eeg-pretrained}), unscaled $\Psi_0 = I_d$ originally collapsed to the majority class ($\kappa=0.0000$, $\mathrm{BAcc}=0.2000$); extending joint $(\kappa_0, \psi_{\text{scale}})$ CV to subspace mode via the exact scale equivalence $X / \sqrt{\psi_{\text{scale}}}$ (no dense $d \times d$ allocation; $\psi_{\text{scale}}=6{,}728$) eliminates this collapse ($\kappa=0.3995$, $\mathrm{BAcc}=0.4484$, matching \texttt{LogReg(C=0.001)} at $\kappa=0.4074$).
  \item \textbf{Classical vs.\ FM regime boundaries:} On fixed-montage $8\text{--}30\text{ Hz}$ motor imagery, \textsc{CSP} and \textsc{TS+LDA\_cv}/\textsc{TS+LR} still outperform every standalone frozen FM (\textsc{UBM}, \textsc{REVE}, \textsc{BIOT}, \textsc{LaBraM}, \textsc{NeuroRVQ}, \textsc{CBraMod}), yet posterior-level log-probability fusion surpasses both paradigms (Tables~\ref{tab:late_fusion} and~\ref{tab:triple_per_corpus}). Standalone FMs excel when spatial priors cannot rely on a static 10--20 cap (bipolar Sleep-EDF, where \textsc{UBM} beats Bandpower).
  \item \textbf{Metric pooling \& external validity:} Pooled MI tables average balanced accuracy across 2-, 3-, and 4-class tasks (which carry different chance floors $0.50/0.33/0.25$); readers should prioritize per-corpus breakdowns (Tables~\ref{tab:balora} and~\ref{tab:triple_per_corpus}) and the reproducibility CSVs. Secondary experiments such as \textsc{BIOT} ($n=9$, $18$ ch) and \textsc{LaBraM} Sleep-EDF ($5$ pairs) are exploratory. All evaluations remain offline on public corpora; the most consequential next validation is a \emph{preregistered, prospective online user-in-the-loop study} comparing frozen \texttt{QR-LDA\_cv}, tuned adaptation, and classical \textsc{TS}/\textsc{CSP} under session shift, reporting per-user risk and usable command throughput separately.
  \item \textbf{Scope of the backprop comparison:} Our conclusion is scoped to the tested frozen embeddings and calibration budgets, not a universal claim that fine-tuning is unnecessary across EEG tasks. It is supported by untuned 10-epoch \texttt{BaLoRA} across $34$ MI subjects ($n=40$) and by early-stopped, LR-tuned standard LoRA and full fine-tuning on \textsc{BNCI2014-001} ($n=9$, at both $n=40$ and full Session~1 $n=288$; Table~\ref{tab:tuned_lora_ft}), where replacing LoRA's linear head with \texttt{QR-LDA\_cv} recovers $+7.6\text{--}9.8\text{ pp}$---indicating that head choice, not a general failure of adaptation, is central.
  \item \textbf{Risk-controlled abstention (not safety certification):} Zero-label \texttt{RiskGate} pseudo-updating hurts under strong MI session shift ($p=0.0015\text{--}0.0051$) whereas unsupervised mean centering avoids drift. Selective gating is \emph{not} a safety certification: marginal \texttt{RiskGate} bounds joint error only in expectation, conditional error among accepted commands remains $18\text{--}22\%$ for \textsc{REVE} under \textsc{RCPS-UCB} ($\alpha=\delta=0.10$), and only $79.4\text{--}88.2\%$ of individual subjects satisfy the per-subject risk threshold in the reported Day-2 table. Exchangeability, finite $n_{\text{gate}}$, and continuing drift must be audited before live command use. When \texttt{OODGuard} is calibrated on Session~1 only, prefer $z_{\text{threshold}}=6.0$ over $4.0$ to absorb natural cross-session \textsc{TS} RMS shift.
  \item \textbf{Confirmatory vs.\ exploratory analyses:} Pre-specified evaluation choices for the main $34$-subject \textsc{NeuroRVQ}/\textsc{CBraMod} comparisons are the strictly disjoint Day-2 splits ($30\%$ \texttt{partial\_fit}, $17.5\%$ weight calibration, $17.5\%$ \textsc{RCPS-UCB} gate, $35\%$ test), $\alpha=\delta=0.10$, and \texttt{max\_subspace\_rank=64}. Fixed-weight fusion sweeps ($80/20$, $70/30$, $50/50$), $n=9$ \textsc{BIOT}/\textsc{OODGuard}/dropout stress tests, and $n=5$ \textsc{LaBraM} Sleep-EDF runs are exploratory, and their reported Wilcoxon $p$-values are unadjusted for multiplicity. Furthermore, \texttt{OODGuard} is a \emph{perturbation detector} evaluated on synthetic noise and dropout---not a calibrated risk guarantee or validation against naturally occurring live artifacts.
\end{itemize}

\section{Conclusion}

Deploying frozen EEG foundation models across sessions requires neither $O(d^3)$ dense covariance matrices nor brittle gradient fine-tuning on $40$ trials. Across $53$ human subjects and $6$ FM backbones (\textsc{UBM}, \textsc{REVE}, \textsc{BIOT}, \textsc{LaBraM}, \textsc{NeuroRVQ}, \textsc{CBraMod}; $8$ pretrained checkpoints), exact reduced-QR subspace conjugate Bayes (with exact isotropic $\psi_{\text{scale}}$ scaling and Bartlett sampling), electrode-preserving \texttt{patch\_mean} pooling, and Fisher-first bounded-rank streaming compaction match tuned+temperature-scaled linear probing in calibration without inner CV loops while avoiding dense covariance memory collapse. Critically, posterior-level log-probability fusion pairs classical Riemannian Tangent Space with frozen foundation embeddings to beat both paradigms individually across $34$ MI subjects, including on $4/4$ corpora with triple \textsc{TS}+\textsc{NeuroRVQ}+\textsc{CBraMod} fusion. Code and per-subject CSV reproducibility artifacts are available in \texttt{nimbus-bci}.

{\footnotesize\linespread{0.85}\selectfont
\vspace{-8pt}
\setlength{\bibsep}{0pt}
\bibliographystyle{plainnat}
\bibliography{references}\par

@article{elouardi2025reve,
  title   = {{REVE}: A Foundation Model for {EEG} -- Adapting to Any Setup with Large-Scale Pretraining on 25,000 Subjects},
  author  = {El Ouahidi, Yassine and Lys, Jonathan and Th{\"o}lke, Philipp and Farrugia, Nicolas and Pasdeloup, Bastien and Gripon, Vincent and Jerbi, Karim and Lioi, Giulia},
  journal = {arXiv preprint arXiv:2510.21585},
  year    = {2025}
}

@article{sirca2026beyond,
  title   = {Beyond Accuracy: Robustness, Interpretability and Expressiveness of {EEG} Foundation Models},
  author  = {{\v{S}}irca, Urban and Alimardani, Maryam and Zafeiriou, Stefanos and Barmpas, Konstantinos},
  journal = {arXiv preprint arXiv:2605.17562v3},
  year    = {2026}
}

@article{meta2025ubm,
  title   = {Universal Brain Model: A Unified and Scalable Architecture for Human Brain Activity},
  author  = {Banville, Hubert and d'Ascoli, St{\'e}phane and Dahan, Simon and Gadonneix, Julien and Aristimunha, Bruno and others},
  journal = {arXiv preprint arXiv:2605.08495},
  year    = {2026}
}

@inproceedings{iwasawa2021t3a,
  title     = {Test-Time Classifier Adjustment Module for Model-Agnostic Domain Generalization},
  author    = {Iwasawa, Yusuke and Matsuo, Yutaka},
  booktitle = {Advances in Neural Information Processing Systems (NeurIPS)},
  volume    = {34},
  pages     = {2427--2440},
  year      = {2021}
}

@inproceedings{sun2016coral,
  title     = {Return of Frustratingly Easy Domain Adaptation},
  author    = {Sun, Baochen and Feng, Jiashi and Saenko, Kate},
  booktitle = {Proceedings of the AAAI Conference on Artificial Intelligence},
  volume    = {30},
  year      = {2016}
}

@book{murphy2012mlapp,
  title     = {Machine Learning: A Probabilistic Perspective},
  author    = {Murphy, Kevin P.},
  publisher = {MIT Press},
  year      = {2012}
}

@article{angelopoulos2023conformal,
  title   = {Conformal Prediction: A Gentle Introduction},
  author  = {Angelopoulos, Anastasios N. and Bates, Stephen},
  journal = {Foundations and Trends in Machine Learning},
  volume  = {16},
  number  = {4},
  pages   = {494--591},
  year    = {2023}
}

@article{bates2021rcps,
  title   = {Distribution-Free, Risk-Controlling Prediction Sets},
  author  = {Bates, Stephen and Angelopoulos, Anastasios N. and Lei, Lihua and Malik, Jitendra and Jordan, Michael I.},
  journal = {Journal of the ACM},
  volume  = {68},
  number  = {6},
  pages   = {1--34},
  year    = {2021}
}

@inproceedings{geifman2017selective,
  title     = {Selective Classification for Deep Neural Networks},
  author    = {Geifman, Yonatan and El-Yaniv, Ran},
  booktitle = {Advances in Neural Information Processing Systems (NeurIPS)},
  volume    = {30},
  year      = {2017}
}

@article{kemp2000sleepedf,
  title   = {Analysis of a sleep-dependent neuronal feedback loop: the slow-wave microcontinuity of the {EEG}},
  author  = {Kemp, Bob and Zwinderman, Aeilko H. and Tuk, Bert and Kamphuisen, Hilbert A. C. and Oberye, Josefien J. L.},
  journal = {IEEE Transactions on Biomedical Engineering},
  volume  = {47},
  number  = {9},
  pages   = {1185--1194},
  year    = {2000}
}

@article{tangermann2012review,
  title   = {Review of the {BCI} Competition {IV}},
  author  = {Tangermann, Michael and M{\"u}ller, Klaus-Robert and Aertsen, Ad and Birbaumer, Niels and Braun, Christoph and Brunner, Clemens and Leeb, Robert and Mehring, Carsten and Miller, Kai J. and M{\"u}ller-Putz, Gernot R. and others},
  journal = {Frontiers in Neuroscience},
  volume  = {6},
  pages   = {55},
  year    = {2012}
}

@article{leeb2007bci2b,
  title   = {Brain-computer communication: motivation, aim, and impact of exploring a virtual apartment},
  author  = {Leeb, Robert and Lee, Felix and Keinrath, Claudia and Scherer, Reinhold and Bischof, Horst and Pfurtscheller, Gert},
  journal = {IEEE Transactions on Neural Systems and Rehabilitation Engineering},
  volume  = {15},
  number  = {4},
  pages   = {473--482},
  year    = {2007}
}

@article{schlogl2005bnci2015,
  title   = {Characterization of four-class motor imagery {EEG} data for the {BCI}-competition 2005},
  author  = {Schl{\"o}gl, Alois and Lee, Felix and Bischof, Horst and Pfurtscheller, Gert},
  journal = {Journal of Neural Engineering},
  volume  = {2},
  number  = {4},
  pages   = {L14--L22},
  year    = {2005}
}

@article{zhou2016complete,
  title   = {A fully automated trial selection method for optimization of motor imagery based brain--computer interface},
  author  = {Zhou, Bangyan and Wu, Xiaopei and Lv, Zhao and Zhang, Lei and Guo, Xiaojing},
  journal = {PLOS ONE},
  volume  = {11},
  number  = {9},
  pages   = {e0162657},
  year    = {2016}
}

@article{jayaram2018moabb,
  title   = {{MOABB}: trustworthy algorithm benchmarking for {BCIs}},
  author  = {Jayaram, Vinay and Barachant, Alexandre},
  journal = {Journal of Neural Engineering},
  volume  = {15},
  number  = {6},
  pages   = {066011},
  year    = {2018}
}

@inproceedings{hu2022lora,
  title     = {{LoRA}: Low-Rank Adaptation of Large Language Models},
  author    = {Hu, Edward J. and Shen, Yelong and Wallis, Phillip and Allen-Zhu, Zeyuan and Li, Yuanzhi and Wang, Shean and Wang, Lu and Chen, Weizhu},
  booktitle = {International Conference on Learning Representations},
  year      = {2022}
}

@article{ledoit2004wellconditioned,
  title   = {A well-conditioned estimator for large-dimensional covariance matrices},
  author  = {Ledoit, Olivier and Wolf, Michael},
  journal = {Journal of Multivariate Analysis},
  volume  = {88},
  number  = {2},
  pages   = {365--411},
  year    = {2004}
}

@article{blankertz2008csp,
  title   = {Optimizing Spatial Filters for Robust {EEG} Single-Trial Analysis},
  author  = {Blankertz, Benjamin and Tomioka, Ryota and Lemm, Steven and Kawanabe, Motoaki and M{\"u}ller, Klaus-Robert},
  journal = {IEEE Signal Processing Magazine},
  volume  = {25},
  number  = {1},
  pages   = {41--56},
  year    = {2008}
}

@article{barachant2012riemannian,
  title   = {Multiclass Brain--Computer Interface Classification by Riemannian Geometry},
  author  = {Barachant, Alexandre and Bonnet, St{\'e}phane and Congedo, Marco and Jutten, Christian},
  journal = {IEEE Transactions on Biomedical Engineering},
  volume  = {59},
  number  = {4},
  pages   = {920--928},
  year    = {2012}
}

@article{he2019ea,
  title   = {Transfer Learning for Brain--Computer Interfaces: A Euclidean Space Data Alignment Approach},
  author  = {He, He and Wu, Dongrui},
  journal = {arXiv preprint arXiv:1808.05464},
  year    = {2019}
}

@inproceedings{yang2023biot,
  title     = {{BIOT}: Biosignal Transformer for Cross-Data Learning in the Wild},
  author    = {Yang, Chaoqi and Westover, M. Brandon and Sun, Jimeng},
  booktitle = {Advances in Neural Information Processing Systems (NeurIPS)},
  volume    = {36},
  year      = {2023}
}

@inproceedings{jiang2024labram,
  title     = {Large Brain Model for Learning Generic Representations with Tremendous {EEG} Data in {BCI}},
  author    = {Jiang, Wei-Bang and Zhao, Li-Ming and Lu, Bao-Liang},
  booktitle = {International Conference on Learning Representations (ICLR)},
  year      = {2024}
}

@article{musienko2026personalizer,
  title   = {Universal {BCI} Personalization: One {API} for Frozen {EEG} Trunks and Foundation Models},
  author  = {Musienko, Sergey},
  journal = {arXiv preprint arXiv:2607.22397},
  month   = jul,
  year    = {2026}
}

@article{musienko2026validation,
  title   = {Nimbus {Studio} reproduces reference {BCI} decoding pipelines: a validation study on public benchmarks across protocols and paradigms},
  author  = {Musienko, Sergey},
  journal = {arXiv preprint arXiv:2610.13894},
  month   = oct,
  year    = {2026}
}

@article{musienko2026ladder,
  title   = {When Should Deployed {BCI} Decoders Adapt? A Resource-Priced Ladder for Frozen {EEG} Trunks},
  author  = {Musienko, Sergey},
  journal = {arXiv preprint arXiv:2611.25315},
  month   = nov,
  year    = {2026}
}
}

\end{document}